\documentclass{article}
\usepackage{iclr2027_conference,times}

\usepackage[utf8]{inputenc} 
\usepackage[T1]{fontenc}    
\usepackage{hyperref}       
\usepackage{url}            
\usepackage{booktabs}       
\usepackage{xcolor} 
\usepackage[normalem]{ulem}
\usepackage{graphicx}       
\usepackage{amsmath}        
\usepackage{amsfonts}       
\usepackage{amsthm}         
\usepackage{amssymb}
\usepackage{bm}             
\usepackage{complexity}     
\usepackage{xparse}         
\usepackage{cleveref}       
\usepackage[shortlabels]{enumitem}
\usepackage{thmtools}
\usepackage{thm-restate}
\usepackage{newtxtext}      
\usepackage{float}
\usepackage{subcaption}

\hypersetup{
    colorlinks,
    linkcolor={red!50!black},
    citecolor={blue!50!black},
    urlcolor={blue!80!black}
}

\usepackage{tikz}
\usetikzlibrary{positioning,calc,fit,backgrounds}

\definecolor{oldblue}{HTML}{4C78A8}
\definecolor{neworange}{HTML}{F28E2B}

\definecolor{cZeroZero}{HTML}{9AA0A6}   
\definecolor{cZeroOne}{HTML}{59A14F}    
\definecolor{cOneZero}{HTML}{E6A23C}    
\definecolor{cOneOne}{HTML}{D64E4E}     

\def\1{\bm{1}}
\newcommand\tw{\operatorname{tw}}

\newtheorem{theorem}{Theorem}
\newtheorem{lemma}{Lemma}

\NewDocumentCommand{\problem}{m m o m}{
    \begin{quote}
    \textsc{#1} \\
    \textbf{Instance:} #2 \\
    \IfValueT{#3}{\textbf{Parameter:} #3 \\}
    \textbf{Task:} #4
    \end{quote}
}

\newlang{\MSO}{MSO}
\newlang{\GML}{GML}
\newlang{\GMLC}{GMLC}
\newclass{\MCR}{MCR}

\newcommand{\nrel}{m}
\newcommand{\attr}{\lambda}

\definecolor{SMblue}{HTML}{791f21}

\definecolor{SMred}{HTML}{C0392B}

\definecolor{myorange}{RGB}{234, 135, 30}

\title{On the Computational Complexity of \\ Explaining Graph Neural Networks}

\author{%
  Christoph Sandrock\thanks{Corresponding authors.} \\
  TU Wien, Vienna, Austria \\
  \texttt{christoph.sandrock@tuwien.ac.at} \\
  \And
  Thomas G\"{a}rtner \\
  TU Wien, Vienna, Austria \\
  \texttt{thomas.gaertner@tuwien.ac.at} \\
  \And
  Sagar Malhotra\footnotemark[1] \\
  TU Wien, Vienna, Austria \\
  \texttt{sagar.malhotra@tuwien.ac.at} \\
}

\iclrfinalcopy 
\begin{document}

\maketitle

\begin{abstract}

We study the computational complexity of \emph{local post-hoc explanations} for graph classification using Graph Neural Networks (GNNs).
These explanations clarify why a GNN predicts a label on a given graph.
Explaining these predictions is key to their safe deployment and can enable scientific knowledge discovery.
\emph{Factual explanations} highlight a subgraph that suffices for the prediction, and \emph{counterfactual explanations} identify a minimal change that flips it.
We use computational complexity to analyse these explanations.
We make three key contributions.
First, we formalise computational problems that capture factual and counterfactual GNN explanations.
Second, we fully characterise their computational complexity. 
Our complexity analysis treats the GNN as fixed, rather than as part of the input, and establishes hardness even in this setting. 
Third, we show that for fixed bounded GNNs, these problems are fixed-parameter tractable on bounded-treewidth graphs.
Our results give a systematic basis for comparing different types of GNN explanations and establish tractability for practically relevant graph classes.

\end{abstract}

\section{Introduction}
We study the computational complexity of explaining predictions made by Graph Neural Networks (GNNs) \citep{DBLP:journals/tnn/ScarselliGTHM09, DBLP:conf/iclr/KipfW17} for binary graph classification tasks. GNNs have proven useful for a wide range of applications,  including molecular property prediction
\citep{DBLP:conf/nips/DuvenaudMABHAA15,DBLP:conf/icml/GilmerSRVD17},
drug-interaction modelling
\citep{DBLP:journals/bioinformatics/ZitnikAL18},
and large-scale recommender systems
\citep{DBLP:conf/kdd/YingHCEHL18}.
Understanding their predictions is fundamental to their safe adoption and can enable scientific knowledge discovery.  
To this end, a variety of \emph{local post-hoc} GNN explainability methods have been proposed \citep{DBLP:conf/nips/YingBYZL19, DBLP:conf/nips/LuoCXYZC020, DBLP:conf/icml/YuanYWLJ21, DBLP:conf/aistats/LucicHTRS22, DBLP:conf/nips/MaGMZL22}. 
These methods take a trained GNN and explain its prediction on a single input graph. 
Two notions of explanation are standard in this setting: \emph{factual} explanations \citep{DBLP:conf/nips/YingBYZL19, DBLP:conf/nips/LuoCXYZC020, DBLP:conf/icml/YuanYWLJ21}, which identify a part of the input graph that suffices for the prediction, and \emph{counterfactual} explanations \citep{DBLP:conf/aistats/LucicHTRS22, DBLP:conf/nips/MaGMZL22}, which identify a minimum change to the input that flips the prediction.

Our analysis complements previous work, which has taxonomically and empirically analysed GNN explanation methods \citep{DBLP:journals/pami/YuanYGJ23, DBLP:journals/csur/LiWY25, DBLP:conf/pkdd/VilliaGPT26, DBLP:conf/pkdd/NeriniZBCP26, DBLP:journals/csur/LongaASCLLP25}.
Computational complexity has proven to be a powerful lens for studying explainability \citep{DBLP:conf/nips/BarceloM0S20, DBLP:conf/icml/BassanAK24,DBLP:conf/iclr/BassanHK26}.
These works have formalised factual and counterfactual explanation as computational problems expressed in terms of \emph{explainability queries}.
However, these analyses are tailored to models operating on fixed-dimensional spaces such as $\mathbb{R}^d$ or $\{0,1\}^d$, and do not directly carry over to GNNs, for two reasons.
First, a single GNN can classify graphs of arbitrary sizes. We therefore study \emph{data complexity}, keeping the GNN fixed while allowing the input graph to vary. Computational complexity results \citep{DBLP:conf/nips/BarceloM0S20} that take the classifier as part of the input do not characterise this setting.
Second, explanations for graphs are expressed in terms of graph substructures, such as subgraphs, edge deletions, and node features.
The formal notions of feature-based explanations for vector spaces do not directly transfer to this setting.
Moreover, graph structure provides an opportunity to identify tractable cases through structural parameters such as treewidth. We make three main contributions:

\begin{table}[H]
    \centering
    \caption{
        Summary of our complexity results for bounded AC-GNNs with a final bounded readout layer.
        Membership holds for all such GNNs, while hardness is established for a fixed GNN.
        All problems are FPT for a fixed GNN when parameterised by the treewidth of the input graph.
    }
    \begin{tabular}{lll}
        \toprule
        Query & Task                                                           & Data complexity        \\
        \midrule
        CSR   & Decide whether the given partial instance is sufficient.       & $\coNP$-complete       \\
        MSR   & Decide whether there is a sufficient reason of size $\leq k$.  & $\Sigma_2^\P$-complete \\
        FMSR  & Return any inclusion-minimal sufficient reason.                & $\FP^\NP$-complete     \\
        CC    & Count prediction-preserving completions.                       & $\#\P$-complete        \\
        MCR   & Decide whether there is a counterfactual at distance $\leq k$. & $\NP$-complete         \\
        \bottomrule
    \end{tabular}
    \label{tab:results}
\end{table}

\textbf{Formal explainability queries.} We formalise explainability queries that capture factual and counterfactual explanations for graph classification as used in the GNN literature. These queries transfer the explanations from vector data \citep{DBLP:conf/nips/BarceloM0S20} to graphs, motivated by notions of explanation used in GNN explainability.

\textbf{Complexity characterisation.}
For each explainability query, we establish completeness for the respective complexity classes.
All results are in \emph{data complexity}, that is, they hold even when the GNN is fixed, and only the input graph varies.
Moreover, our hardness results hold already for GNNs with bounded aggregation and a final bounded readout.

  
\textbf{Fixed-parameter tractability.} We show that for a fixed GNN with bounded aggregations \citep{DBLP:conf/aaai/GrauFW26} and final bounded readout, the explainability queries are fixed-parameter tractable when parameterised by the treewidth of the input graph.
Since real-world graphs such as molecules typically have small treewidth \citep{DBLP:journals/tcs/HorvathR10, yamaguchi2003graph}, this identifies a practically relevant tractable regime.

Our analysis uses logical characterisations of GNN expressivity \citep{DBLP:conf/iclr/BarceloKM0RS20, DBLP:conf/aaai/GrauFW26} combined with algorithmic meta-theorems \citep{DBLP:journals/iandc/Courcelle90, DBLP:journals/dam/CourcelleMR01}.
We use the logical expressivity of a simple GNN architecture with only bounded aggregation over its neighbours and a bounded global readout. 
For hardness, we construct fixed GNNs of this form expressing suitable logical formulas and reduce classical hard problems, such as vertex cover and 4-colourability, to explainability queries on them. 
Furthermore, building on \citet{DBLP:conf/aaai/GrauFW26}, this restricted GNN architecture \emph{exactly} expresses a fragment of two-variable logic with counting. We use this characterisation to encode the explanation problems as formulas in monadic second-order logic. Courcelle's theorem yields fixed-parameter tractability in the treewidth of the input graph.

\paragraph{Organisation of the paper.}
We begin by reviewing related work in \Cref{sec: related_work} and introducing
the necessary preliminaries in \Cref{sec:preliminaries}.
In \Cref{sec:gnn-explanation}, we formalise factual and counterfactual GNN explanations
as computational problems, and analyse their computational complexity in \Cref{sec:complexity-results}.
In \Cref{sec:fpt}, we establish fixed-parameter tractability for all the analysed explainability queries.
We conclude and discuss limitations of our work
in \Cref{sec:conclusions}. Full proofs are provided in the appendix.

\section{Related Work}
\label{sec: related_work}
We discuss methods for factual and counterfactual GNN explanations, followed by complexity-theoretic approaches to analysing explainability. We focus on local post-hoc explanations, i.e., explanations at the instance level (local) obtained from a trained GNN (post-hoc). In the following, we discuss the works closest to our analysis; we refer the reader to \citet{DBLP:journals/pami/YuanYGJ23, DBLP:journals/csur/LongaASCLLP25, DBLP:journals/csur/LiWY25, DBLP:journals/isci/MaLLM26} for broader surveys on GNN explainability.


\paragraph{Factual GNN explanations.}
Factual explanations identify parts of an input graph that support its prediction, often selecting nodes, edges, and node features.
\citet{DBLP:conf/nips/YingBYZL19} and \citet{,DBLP:conf/nips/LuoCXYZC020} use mutual-information-based objectives to seek compact subgraphs that preserve the GNN's original prediction.
More recent work has introduced stricter conditions for faithful subgraph explanations \citep{DBLP:journals/tkde/FunkeKRA23, DBLP:conf/iclr/Zheng0W0CC0L24,DBLP:conf/icml/AzzolinMPT25,DBLP:conf/iclr/AzzolinTLPM26}. These approaches pursue different notions of \emph{sufficiency}: the selected subgraph explanation should fix the prediction (with high probability) even when the rest of the graph is changed.
\citet{DBLP:journals/tkde/FunkeKRA23} seek sparse selections of nodes and features whose fixed values preserve the prediction with high probability when the unselected node features are set randomly.
\citet{DBLP:conf/iclr/Zheng0W0CC0L24} define robust fidelity measures for evaluating explanation faithfulness. Their sufficiency-oriented variant keeps an explanation subgraph fixed and randomly removes non-fixed edges from the original graph, measuring the expected change in the GNN’s probability for a given class.
It thus evaluates prediction preservation under sampled edge completions.
\citet{DBLP:conf/icml/AzzolinMPT25,DBLP:conf/iclr/AzzolinTLPM26} define sufficient subgraphs that must preserve the prediction across every admissible completion within the input graph. 
Additionally, explanation methods often aim for compact explanations \citep{DBLP:conf/nips/YingBYZL19, DBLP:conf/nips/LuoCXYZC020, DBLP:journals/tkde/FunkeKRA23, DBLP:conf/icml/AzzolinMPT25}.
We formalise these ideas as \emph{minimal sufficient reasons} for graphs,
which treat both graph structure and node attributes in the set of allowed perturbations. 
We also study \emph{count completions}, which count the admissible completions of an explanation within the input graph that preserve the original prediction. The normalised count provides a quantitative measure of sufficiency, analogous to sufficiency-based faithfulness metrics \citep{DBLP:conf/iclr/AzzolinTLPM26,DBLP:conf/iclr/Zheng0W0CC0L24}.

\paragraph{Counterfactual GNN explanations.}
Counterfactual methods seek changes to an input graph that flip a trained GNN's prediction.
\citet{DBLP:conf/aistats/LucicHTRS22} seek a small set of edge deletions that change a prediction.
\citet{DBLP:conf/nips/BajajCXPWLZ21, DBLP:conf/www/TanGFGX0Z22, DBLP:conf/icde/QiuW0W24} combine counterfactual objectives with additional sparsity and robustness requirements.
Generative approaches pursue prediction-changing edits that remain in-distribution \citep{DBLP:conf/nips/MaGMZL22,DBLP:conf/nips/ChenWGY23,DBLP:conf/aaai/Prado-RomeroPS24}.
Our \emph{Minimum Change Required} query formalises the underlying discrete decision problem:
Can we flip the GNN prediction by applying $k$ edits, where each one either deletes one edge or flips one attribute value?
This models the sparsity criteria used by practical counterfactual methods.

\paragraph{Formalisation and complexity of explainability.}


Recent work has analysed explanations for classifiers operating on vector data. 
This includes Bayesian networks~\citep{DBLP:conf/ijcai/ShihCD18, DBLP:conf/ecai/DarwicheH20, DBLP:journals/jolli/DarwicheH23}, decision trees~\citep{DBLP:journals/dke/AudemardBBKLM22}, linear classifiers~\citep{DBLP:conf/nips/0001GCIN20}, and multi-layer perceptrons~\citep{DBLP:conf/nips/BarceloM0S20, DBLP:conf/icml/BassanAK24}.

Our formal view is closest to that of \citet{DBLP:conf/nips/BarceloM0S20},
who study similar explainability queries for vector data.
In their setting, the classifier is part of the input, allowing
hardness reductions to construct a different classifier for each
instance of a hard problem.
We formalise graph analogues of these queries and study
their \emph{data complexity}, fixing the GNN while allowing the
input graph to vary.
Consequently, hardness proofs that rely on varying the classifier
do not transfer directly to our setting.
Moreover, the graph structure allows us to exploit structural
parameters, such as treewidth, to establish fixed-parameter
tractability results.

\section{Preliminaries}
\label{sec:preliminaries}

This section introduces the background and notation for graphs, logic, and complexity used throughout the paper. We concentrate on the problem of binary graph classification.

\paragraph{Graphs, partial instances, and completions.}
We work with finite, simple, undirected graphs with binary node attributes.
A graph is a triple $G=(V,E,\attr)$, where $V(G)=V$ is a finite set of
nodes, $E(G)=E$ is a set of undirected edges, and
$\attr=(\attr_1,\dots,\attr_\nrel)$ with $\attr_i : V \to \{0,1\}$
specifies the node attributes.
We also write $\attr(v) = (\attr_1(v), \dots, \attr_\nrel(v))$,
and omit $\attr$ from $G = (V, E)$ whenever $G$ has no attributes.
We denote by $N_G(v)$ the neighbours of $v$ in $G$.

A \emph{partial instance} of $G$, written $S \preceq G$,
is a tuple $S = (E_S, \attr_S)$, where $E_S \subseteq E$ fixes a set of edges and $\attr_S = (\attr_{1}^S,\dots,\attr_{\nrel}^S)$
is obtained from $\attr$ by replacing zero or more attribute values with $\bot$.
That is, $\attr_S$ fixes some attributes from $G$, while leaving others unspecified ($\bot$).
The \emph{size} of a partial instance $S$ is
\begin{equation*}
    |S| := |E_S| + \sum_{i=1}^m|\{v \in V : \attr_i^S(v) \neq \bot\}|.
\end{equation*}
A \emph{completion} of $S$ relative to $G$ is a graph
$\bar{G} = (V, \bar{E}, \bar{\attr})$ with $S \preceq \bar{G}$ and $\bar{E} \subseteq E$.
That is, a completion replaces all undefined attributes with 0 or 1, and potentially adds edges from $E(G)$.
Thus, the underlying graph $(V, \bar{E})$ of every completion is a spanning subgraph of $(V, E)$.

\paragraph{GNNs and logic.}
We use a logical characterisation of GNN expressivity.
\citet{DBLP:conf/iclr/BarceloKM0RS20} show that \emph{Aggregate-Combine GNNs} (AC-GNNs) capture node classifiers expressible in \emph{Graded Modal logic} ($\GML$).
That is, for each node classifier in $\GML$, there exists an AC-GNN computing the same function.
In the following, we briefly revisit AC-GNNs and $\GML$. 
In an AC-GNN with $L$ layers, each layer $l \in \{0, 1, \dots, L-1 \}$ computes node features using a combination and aggregation function as follows:
\begin{equation*}
    h^{(l+1)}(v) = \operatorname{comb}^{(l)}\bigl(h^{(l)}(v), \operatorname{agg}^{(l)}(\{\!\{h^{(l)}(u) \mid u \in N_G(v)\}\!\})\bigr) ,
\end{equation*}
where the initial features are defined as $h^{(0)}(v) = (\attr_1(v), \dots, \attr_\nrel(v))$.
We denote the computed node features on graph $G$ by $h^G(v) = h^{(L)}(v)$.

Graded modal logic ($\GML$) is a local fragment of two-variable first-order logic with counting in which each formula has one free variable and counting quantifiers range over neighbours.
Formally, $\GML$ formulas $\psi(x)$ are constructed as
\begin{equation*}
    \psi(x) ::= P_i(x) \mid \lnot \psi(x) \mid \psi(x) \land \psi(x) \mid \exists^{\geq p}y \, (E(x,y) \land \psi(y)) ,
\end{equation*}
where $P_i$ with $i \in \{1, \dots, \nrel\}$ is a predicate symbol and $p \in \mathbb{N}$.
We will also use the equivalent notation $G = (V, E, P_1, \dots , P_\nrel)$ for the graph with predicates $P_i = \{v \in V : \attr_i(v)=1\}$.
For a $\GML$ formula $\psi(x)$, a graph $G$, and a vertex $v$ we write $G \models \psi(v)$ to denote that $G$ satisfies $\psi$ if $x$ is interpreted by $v$.
Graded modal logic with global counting ($\GMLC$) extends $\GML$
with global counting quantifiers of the form $\exists^{\geq p} y\,\varphi(y)$
where $\varphi$ is a $\GMLC$ formula.
Unlike graded modal quantifiers, which count neighbours
of the current vertex, global counting quantifiers range
over all vertices of the graph.
Formally, $G \models \exists^{\geq p} y\,\varphi(y)$ iff $|\{v\in V : G\models\varphi(v)\}|\geq p$.
Since $\varphi(y)$ has at most one free variable, the
global counting quantifier always produces a closed sentence.
Thus, $\GMLC$ can combine local node properties
with global graph properties. 

While every node classifier in $\GML$ is captured by an AC-GNN,
the converse does not hold: Not every AC-GNN can be expressed by a fixed formula in $\GML$.
This is because AC-GNNs can process unbounded multiplicities in the aggregation function.
To prevent this, \citet{DBLP:conf/aaai/GrauFW26} proposed \emph{bounded GNNs}.
A function $f$ is $K$-bounded if $f(M) = f(M_K)$ for all multisets $M$,
where $M_K$ is the multiset obtained from $M$ by capping all multiplicities at $K$.
An AC-GNN is $K$-bounded if all used aggregation functions are $K$-bounded.
They show that bounded AC-GNNs are exactly as expressive as $\GML$ node classifiers.


Since we consider graph classification, we transfer their result to $\GMLC$ graph classifiers.
To obtain a class of GNNs that is equivalent to $\GMLC$ sentences, we take node features computed by a bounded AC-GNN and apply a final bounded readout layer, followed by a classification head.
More formally, we define
\begin{equation*}
    h^G := \operatorname{read}(\{\!\{h^G(v) : v \in V\}\!\})
\end{equation*}
and consider the GNN $\mathcal{M}(G) = \operatorname{cls}(h^G)$ for an arbitrary classification head.
Note that we only introduce a readout in the final layer.
We call $\mathcal{M}$ a \emph{bounded AC-GNN with bounded readout} if the node features are computed by a bounded AC-GNN and the final readout is bounded.
The following result shows that these GNNs are precisely as expressive as $\GMLC$ graph classifiers.
\begin{restatable}{theorem}{characterisation}
    \label{cor:characterisation}
    A Boolean graph classifier is computable by a bounded AC-GNN with final bounded readout if and only if it is definable by a $\GMLC$ sentence.
\end{restatable}

This conversion is the basis for all hardness and fixed-parameter tractability results.
Throughout the paper, we denote by $\mathcal{M}_\varphi$ a bounded AC-GNN with bounded readout that computes the same function as the $\GMLC$ sentence $\varphi$.
%
All hardness proofs throughout the paper use $\GMLC$ sentences and, hence,
apply to bounded AC-GNNs with a final bounded readout and all more expressive architectures.
The matching upper bounds only require that the GNN can be evaluated in polynomial time.
The results in \Cref{sec:fpt} establish fixed-parameter tractability for fixed GNNs expressible by $\GMLC$ graph classifiers,
covering bounded AC-GNNs with final bounded readout.
In the remainder of this paper, by GNNs we mean bounded AC-GNNs with a final bounded readout.

\paragraph{Computational complexity.}
We study decision, search, and counting problems.
For background on computational complexity, we refer the reader to \citet{DBLP:books/daglib/0023084}.
The \emph{decision} complexity classes relevant to this paper are $\P$, $\NP$, $\coNP$, and $\Sigma_2^\P$.
For all decision problems, we use polynomial-time many-one reductions.
The task in \emph{search problems} is to output an arbitrary valid solution (or state that there is none) rather than decide whether a solution exists. We write $\FP$ for the class of search problems solvable in deterministic polynomial time and $\FP^\NP$ for the class of search problems solvable in deterministic polynomial time with access to an $\NP$ oracle.
The task in \emph{counting problems} is to count the number of valid solutions to a given problem.
We are interested in the class $\#\P$ consisting of all counting problems whose solution
is the number of accepting paths of a nondeterministic Turing machine running in polynomial time.
For both search and counting problems, we use polynomial-time Turing reductions.

For all three types of problems, we also study the \emph{parametrised complexity}. A parameterisation assigns to every instance $I$ a parameter $\kappa(I) \in \mathbb{N}$. A problem is \emph{fixed-parameter tractable} (FPT) with respect to $\kappa$ if every instance $I$ of size $n$ can be solved in time $f(\kappa(I)) \cdot n^{O(1)}$ for some computable function $f$.
We are particularly interested in the \emph{treewidth} of a graph \citep{DBLP:books/sp/CyganFKLMPPS15}.
Intuitively, this parameter measures how similar the graph is to a tree.

Throughout the paper, we investigate the \emph{data complexity} of the problems under consideration.
That is, the GNN $\mathcal{M}$ is fixed and not part of the input.

\section{Formal Explanations for Graph Neural Networks}
\label{sec:gnn-explanation}
This section formalises the GNN explainability queries we analyse. Throughout, we fix a GNN $\mathcal{M}$.

\paragraph{Sufficient reasons.}

Let $\mathcal{M}$ be a GNN and $G$ be a graph.
A \emph{sufficient reason} for $G$ with respect to $\mathcal{M}$ is a partial instance $S \preceq G$ such that $\mathcal{M}(G) = \mathcal{M}(\bar{G})$ for all completions $\bar{G}$ of $S$.

This definition formalises the requirement that the information fixed by $S$ determines the prediction on every admissible completion within $G$.
Similar criteria or approximate versions thereof are required by many practical GNN explainability methods \citep{DBLP:conf/nips/YingBYZL19,DBLP:conf/nips/LuoCXYZC020,DBLP:conf/icml/AzzolinMPT25,DBLP:conf/iclr/AzzolinTLPM26}.
We observe that every graph has a sufficient reason with respect to every GNN, as the full specification is a trivial sufficient reason.
%
We first define the problem of checking whether a given partial instance is sufficient.
\problem{CheckSufficientReason (CSR)}
{Graph $G$, partial instance $S \preceq G$.}
{Decide whether $S$ is a sufficient reason for $G$ with respect to $\mathcal{M}$.}

In practice, it is often beneficial for explanations to be small,
as small explanations are naturally more interpretable and informative.
We formalise this idea as a decision problem that asks whether a sufficient reason of size at most $k$ exists.
Note that hardness of the decision problem directly implies hardness of finding a sufficient reason of minimum cardinality.
\problem{MinimumSufficientReason (MSR)}
{Graph $G$, and $k \in \mathbb{N}$.}
{Decide whether there is a sufficient reason for $G$ w.r.t. $\mathcal{M}$ of size $\leq k$.}
%

Requiring a sufficient reason to have minimum cardinality can be
too restrictive. We therefore also consider \emph{inclusion-minimal
sufficient reasons} \citep{DBLP:conf/icml/AzzolinMPT25}.
A sufficient reason $S$ for $G$ is \emph{minimal} if there is no
other sufficient reason $S' \preceq G$, $S' \neq S$ such that
$E(S') \subseteq E(S)$, and $\attr_{S'}$ specifies only node
attributes specified by $\attr_S$.
Every sufficient reason contains a minimal sufficient reason.
Thus, for any $k$, a sufficient reason of size at most $k$
exists if and only if a minimal sufficient reason of size
at most $k$ exists. The size-bounded decision problem
therefore coincides with MSR. We thus study the
corresponding search problem of finding a minimal
sufficient reason.
\problem{FindMinimalSufficientReason (FMSR)}
{Graph $G$.}
{Find a minimal sufficient reason $S$ for $G$ with respect to $\mathcal{M}$.}

Throughout the paper, \emph{minimum sufficient reasons} are cardinality-minimal, while \emph{minimal sufficient reasons} are inclusion-minimal.

\paragraph{Count completions and probabilistic sufficiency.}
Many practical approaches aim for a notion of probabilistic sufficiency~\citep{DBLP:journals/tkde/FunkeKRA23,
DBLP:conf/iclr/Zheng0W0CC0L24}.
They search for or check a partial instance whose completions preserve the GNN
prediction with high probability.
For uniformly sampled completions, we formalise this by counting
the prediction-preserving completions.
\problem{CountCompletions (CC)}
{Graph $G$, partial instance $S \preceq G$.}
{Count the completions $\bar{G}$ of $S$ relative to $G$ satisfying $\mathcal{M}(\bar{G}) = \mathcal{M}(G)$.}

Since the total number of completions is straightforward to compute, CC also allows us to compute the probability that a uniformly sampled completion preserves the GNN's prediction.

\paragraph{Counterfactual explanations.}

Counterfactual explanations are graphs that flip the GNN prediction while being similar to the original graph.
To measure this similarity, we usually fix a set of allowed changes.
In this paper, we consider \emph{attribute flips} \citep{DBLP:conf/www/TanGFGX0Z22} and \emph{edge deletions} \citep{DBLP:conf/aistats/LucicHTRS22}.
Thus, for graphs $G$ and $G'$ with $V(G')=V(G)$ and $E(G')\subseteq E(G)$ we define
\begin{equation*}
    d(G, G') := |E(G) \setminus E(G')| + \sum_{i=1}^\nrel |\{v \in V : \attr_i^G(v) \neq \attr_i^{G'}(v)\}|.
\end{equation*}
For a GNN $\mathcal{M}$ and a graph $G$, we say that $G'$ is a \emph{counterfactual at distance $k$} if $d(G, G') = k$ and $\mathcal{M}(G') \neq \mathcal{M}(G)$. We define the corresponding decision problem as follows:

\problem{MinimumChangeRequired (MCR)}
{Graph $G$, and $k \in \mathbb{N}$.}
{Decide whether there is a counterfactual at distance at most $k$.}


\section{Computational Complexity of GNN Explanations}
\label{sec:complexity-results}

This section presents our main complexity results for the explainability queries defined in \Cref{sec:gnn-explanation}. \Cref{cor:characterisation} shows that bounded AC-GNNs with only one final bounded readout can express all sentences in $\GMLC$. 
By showing hardness for specific $\GMLC$ graph classifiers, we establish hardness of explanations already for restricted GNN architectures.
We provide detailed proofs for all theorems in \Cref{app:completeness}.
Importantly, the hardness results already hold for graphs without node attributes (see \Cref{app:edge-only}).
We begin with the analysis of checking (or verifying) sufficient reasons. As the following theorem shows, this problem is already intractable in general.
\begin{restatable}{theorem}{csrcompleteness}
    \label{thm:csr-completeness}
    \textsc{CheckSufficientReason} is \coNP-complete in data complexity.
\end{restatable}

\begin{proof}
    For membership, fix a GNN $\mathcal M$.
    If $S$ is not a sufficient reason for $G$, there exists a completion $\bar G$ of $S$
    relative to $G$ such that $\mathcal{M}(\bar G) \neq \mathcal{M}(G)$.
    Since this completion has polynomial size and can be verified in polynomial time,
    this shows that $\mathrm{CSR}_\mathcal{M} \in \coNP$.
    
    For hardness, we reduce from \textsc{Non-4-Colourability}.
    Let $H = (V, E)$ be a graph for which we want to decide \textsc{Non-4-Colourability}.
    Without loss of generality, assume that $E$ is not empty.
    We define the graph $G = (V, E, \attr_G)$ that keeps the nodes and edges from $H$
    and adds two node attributes $\attr_G(v) = (1, 1)$ for all $v \in V$.
    We denote these attributes using unary predicates $P_1(v)$ and $P_2(v)$.
    The attributes encode four distinct colours, which we define with the following $\GML$ formulas:
    \begin{equation*}
    \begin{aligned}
        c_1(x) &= \neg P_1(x) \land \neg P_2(x), \quad &c_3(x) &=      P_1(x) \land \neg P_2(x), \\
        c_2(x) &= \neg P_1(x) \land      P_2(x), \quad &c_4(x) &=      P_1(x) \land      P_2(x).\\
    \end{aligned}
    \end{equation*}
    That is, node $v$ has colour $i$ iff $G \models c_i(v)$.
    We construct the fixed $\GMLC$ sentence
    \begin{equation*}
        \varphi := \exists x \bigvee_{i=1}^4 \big(c_i(x) \land \exists y (E(x,y) \land c_i(y))\big).
    \end{equation*}
    Thus, $\varphi$ holds precisely when the encoded colours induce a monochromatic edge.
    By \Cref{cor:characterisation}, we fix an equivalent GNN $\mathcal{M}_\varphi$.
    Since $\attr_G$ assigns the same colour to each node and we assumed $E \neq \emptyset$,
    we have $\mathcal{M}_\varphi(G) = 1$.
    Let $S = (E, \attr_S)$ with $\attr_S(v)$ undefined for all $v \in V$.
    Since $E(S) = E$, all completions $\bar{G}$ of $S$ relative to $G$ have edge set $E(\bar{G})=E$.
    Since $S$ leaves all attributes undefined, the completions of $S$ correspond to all assignments of four colours to $V$.
    $S$ is sufficient if and only if $\mathcal{M_\varphi}(\bar{G}) = 1$ for all completions $\bar{G}$.
    By the above argument, this holds precisely if each assignment of four colours induces a monochromatic edge,
    which is equivalent to $H$ not being 4-colourable.
    The construction is polynomial and $\mathcal M_\varphi$ is fixed, establishing $\coNP$-hardness in data complexity.
\end{proof}

    


Next, we investigate the minimisation problem.
We show that determining whether a sufficient reason of size at most $k$ exists is $\Sigma_2^\P$-complete in general.
This class contains all problems that can be solved in nondeterministic polynomial time, given access to an $\NP$ (or $\coNP$) oracle.

\begin{figure}
    \centering
    \resizebox{0.7\linewidth}{!}{%
    \begin{tikzpicture}[
    x=0.8cm,
    y=0.8cm,
    font=\small,
    vertex/.style={
        draw,
        circle,
        minimum size=7mm,
        inner sep=1pt
    },
    edge/.style={
        draw=gray!30,,
        thick,
    },
    annotation/.style={
        text=blue!70!black
    }
]

\node[font=\normalsize] at (0,4.4) {
    $\Psi = \exists X\forall Y \,
    \bigl(
        (x_1 \land \neg x_2 \land y_1)
        \lor
        (x_1 \land x_3 \land \neg y_1)
    \bigr)$
};

\node[vertex] (vx1) at (-4.5,2.8) {$x_1$};
\node[vertex] (vx2) at (-1.5,2.8) {$x_2$};
\node[vertex] (vx3) at ( 1.5,2.8) {$x_3$};
\node[vertex] (vy1) at ( 4.5,2.8) {$y_1$};

\node[vertex] (lx1a) at (-5.5,0.5) {$x_1$};
\node[vertex] (lnx2) at (-3.2,0.5) {$\neg x_2$};
\node[vertex] (ly1)  at (-0.9,0.5) {$y_1$};

\node[vertex] (lx1b) at ( 1.4,0.5) {$x_1$};
\node[vertex] (lx3)  at ( 3.7,0.5) {$x_3$};
\node[vertex] (lny1) at ( 6.0,0.5) {$\neg y_1$};

\draw[edge] (vx1) -- (lx1a);
\draw[edge] (vx1) -- (lx1b);

\draw[edge] (vx2) -- (lnx2);
\draw[edge] (vx3) -- (lx3);

\draw[edge] (vy1) -- (ly1);
\draw[edge] (vy1) -- (lny1);

\node[vertex] (c1) at (-3.2,-1.8) {$c_1$};
\node[vertex] (c2) at ( 3.7,-1.8) {$c_2$};

\node[annotation, below=0mm of c1] {$\mathsf{Cl}$};
\node[annotation, below=0mm of c2] {$\mathsf{Cl}$};

\draw[edge] (lx1a) -- (c1);
\draw[edge] (lnx2) -- (c1);
\draw[edge] (ly1)  -- (c1);

\draw[edge] (lx1b) -- (c2);
\draw[edge] (lx3)  -- (c2);
\draw[edge] (lny1) -- (c2);

\node[annotation, above=0mm of vx1] {$\mathsf{Ex}$};
\node[annotation, above=0mm of vx2] {$\mathsf{Ex}$};
\node[annotation, above=0mm of vx3] {$\mathsf{Ex}$};
\node[annotation, above=0mm of vy1] {$\mathsf{Un}$};

\node[annotation, left=0mm of vx1, yshift=+2mm] {$\mathsf{T}$};
\node[annotation, left=0mm of vx1, yshift=-2mm] {$\mathsf{F}$};

\node[annotation, left=0mm of vx2, yshift=+2mm] {$\mathsf{T}$};
\node[annotation, left=0mm of vx2, yshift=-2mm] {$\mathsf{F}$};

\node[annotation, left=0mm of vx3, yshift=+2mm] {$\mathsf{T}$};
\node[annotation, left=0mm of vx3, yshift=-2mm] {$\mathsf{F}$};

\node[annotation, right=0mm of vy1] {$\mathsf{B}$};

\node[annotation, above=0mm of lx1a] {$\mathsf{Pos}$};
\node[annotation, above=0mm of lnx2] {$\mathsf{Neg}$};
\node[annotation, above=0mm of ly1]  {$\mathsf{Pos}$};

\node[annotation, above=0mm of lx1b] {$\mathsf{Pos}$};
\node[annotation, above=0mm of lx3]  {$\mathsf{Pos}$};
\node[annotation, above=0mm of lny1] {$\mathsf{Neg}$};

\end{tikzpicture}
    }
    \caption{
        Illustration of the graph encoding used in the
        $\Sigma_2^\P$-hardness proof for minimum sufficient reasons in \Cref{thm:msr-completeness}.
        Vertices represent variables, literal occurrences, and clauses.
        Each literal vertex is connected to its corresponding variable
        and clause vertices. Node attributes are in blue.
    }
    \label{fig:msr-hardness}
\end{figure}
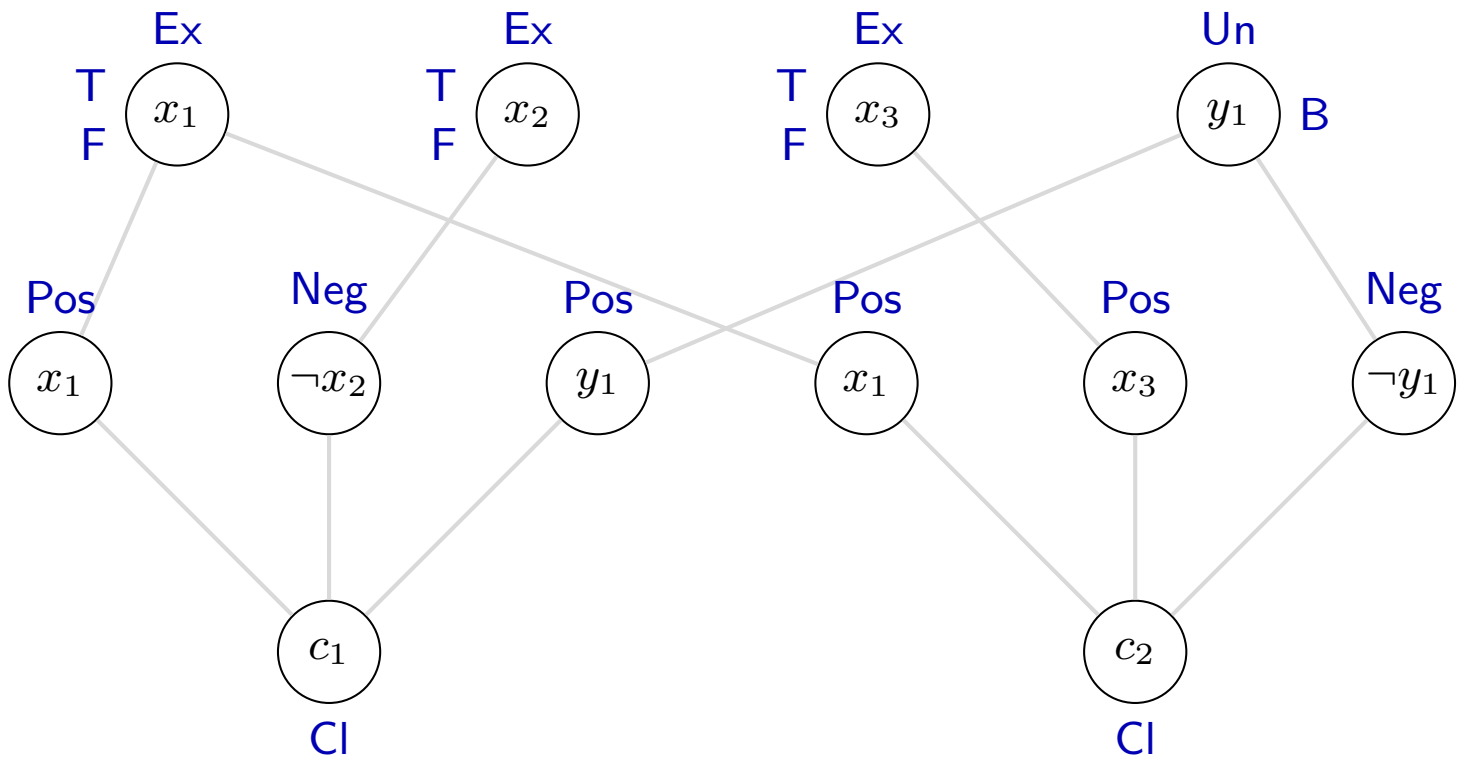

\begin{restatable}{theorem}{msrcompleteness}
    \label{thm:msr-completeness}
    \textsc{MinimumSufficientReason} is $\Sigma_2^\P$-complete in data complexity.
\end{restatable}

\begin{proof}[Proof sketch]
    MSR has the $\exists\forall$ structure typical for $\Sigma_2^\P$ problems: \emph{There exists} a partial instance $S$ such that \emph{for all} completions of $S$ relative to $G$, the evaluation of the GNN is the same.
    For membership, fix a GNN $\mathcal{M}$. Given $G$ and a size bound $k$, we nondeterministically guess a partial instance $S \preceq G$ of size at most $k$ and check its sufficiency using a $\mathrm{CSR}_{\mathcal M}$ oracle. Since this oracle is in $\coNP$, this establishes membership in $\Sigma_2^\P$.
    
    For hardness, we reduce from $\exists\forall$-3DNF-$\SAT$.
    An instance of this problem is a
    quantified Boolean formula (QBF) $\Psi = \exists X \forall Y \psi(X, Y)$, where $\psi(X, Y)$ is in 3-DNF.
    The task is to decide whether $\Psi$ is true, that is, whether there exists a truth assignment to the variables in $X$ such that $\psi(X, Y)$ is satisfied for all truth assignments to the variables in $Y$.

    We encode a given QBF using variable vertices, clause vertices, and one vertex per literal occurrence.
    Further, we add attributes to the variable vertices that encode a truth assignment to $X$ and $Y$.
    The fixed GNN checks whether its input graph encodes a valid QBF, and whether one clause is satisfied under the encoded variable assignment.
    We show that every sufficient reason must fix the encoded QBF structure and determine an assignment to the existential variables $X$.
    These requirements yield a lower bound $k_\Psi$ on its size.
    At this bound, the universal assignment remains unrestricted, and the construction ensures that sufficiency is equivalent to $\psi$ holding for every assignment to $Y$.
    Consequently, $G_\Psi$ admits a sufficient reason of size at most $k_\Psi$ if and only if $\Psi$ is true.
    Since the GNN is fixed and only the graph and the size bound depend on $\Psi$, this establishes hardness in data complexity. 
\end{proof}

Next, we consider the problem of finding a minimal sufficient reason.
Since this is formulated as a search problem, the complexity class differs from that in standard (decision) complexity.
It turns out that the problem falls in the class $\FP^\NP$ of search problems that can be solved in polynomial time with access to an $\NP$ oracle.
This means that (under standard complexity assumptions), although easier than MSR, finding an inclusion-minimal sufficient reason remains intractable in general.
\begin{restatable}{theorem}{fmsrcompleteness}
    \label{thm:fmsr-completeness}
    \textsc{FindMinimalSufficientReason} is $\FP^\NP$-complete in data complexity.
\end{restatable}
\begin{proof}[Proof sketch]
    For membership, we fix a GNN $\mathcal{M}$.
    We use a simple greedy deletion algorithm, starting with a fully specified instance $S$.
    For each specified edge and node attribute, we use a $\mathrm{CSR}_\mathcal{M}$ oracle to decide whether we can remove it from $S$.
    After checking each element once, we return the obtained partial instance.
    By the monotonicity of sufficient reasons, this partial instance is minimal.

    For hardness, we show that we can simulate any $\NP$ oracle using FMSR.
    More specifically, we reduce from \textsc{Non-4-Colourability} in such a way that the reduction works for an arbitrary FMSR solution.
    The construction is similar to the one in the proof of \Cref{thm:csr-completeness}.
    However, we must additionally ensure that \emph{each} minimal sufficient reason solves the colourability problem.
    This does not hold for the previous construction, since a single monochromatic edge already certifies that a colouring is invalid.
    To overcome this, we modify $\mathcal{M}$ such that it additionally requires the instance encoding to be specified.
    Thus, every sufficient reason contains the entire graph structure and may only leave the colour attributes unspecified.
    We show that the instance encoding alone is the \emph{unique} minimal sufficient reason if and only if the input graph $H$ is not 4-colourable.
\end{proof}

\begin{restatable}{theorem}{countcompleteness}
    \label{thm:count-completeness}
    \textsc{CountCompletions} is $\#\P$-complete in data complexity.
\end{restatable}
\begin{proof}[Proof sketch]
    For membership, fix a GNN $\mathcal{M}$. Given a graph $G$ and a partial instance $S \preceq G$,
    nondeterministically guess a completion $\bar G$ of $S$ relative to $G$.
    If $\mathcal{M}(\bar G) = \mathcal{M}(G)$, accept it. The number of
    accepting computations equals the number of label-preserving completions.

    For hardness, we reduce from $\#$\textsc{IndependentSet} \citep[similar to][]{DBLP:conf/aaai/KulaKWWK26}.
    We add a single attribute $\attr$ to the input graph $G$ that is set to 0 everywhere.
    Let $S$ be the partial instance that fixes all edges but no attributes.
    Then, there is a bijection between subsets of $V(G)$ and completions of $S$.
    We construct a fixed GNN $\mathcal{M}$ with $\mathcal{M}(G) = 1$ iff the set of vertices with $\attr(v) = 1$ is an independent set.
    Since $\attr_G(v)=0$ for all nodes $v$ in $G$, $\mathcal{M}(G)=1$.
    Thus, the prediction-preserving completions $\bar G$ of $S$ correspond bijectively to independent sets in $G$.
    This shows that counting completions of $S$ is equivalent to counting independent sets.
\end{proof}


Finally, we consider counterfactual explanations. We show that, in general, it is intractable to decide whether a counterfactual at distance at most $k$ exists.

\begin{restatable}{theorem}{mcrcompleteness}
    \label{thm:mcr-completeness}
    \textsc{MinimumChangeRequired} is \NP-complete in data complexity.
\end{restatable}
\begin{proof}[Proof sketch]
    For membership, fix a GNN $\mathcal{M}$.
    A counterfactual for $\mathcal{M}(G)$ is a graph $\bar G$ with $\mathcal{M}(\bar G) \neq \mathcal{M}(G)$ that is obtained from $G$ by removing edges and flipping node attributes.
    We can nondeterministically guess at most $k$ such changes and
    verify $\mathcal{M}(G) \neq \mathcal{M}(\bar G)$ for each resulting graph $\bar G$.
    Hence, $\mathrm{MCR}_\mathcal{M} \in \NP$.

    For hardness, we reduce from \textsc{VertexCover} similar to \citet{DBLP:conf/nips/BarceloM0S20}.
    Given an input graph $H = (V, E)$ with $E \neq \emptyset$, we construct a graph $G$ with the same structure and one attribute $\attr_G$ that is 0 everywhere.
    We construct a fixed GNN $\mathcal{M}$ that predicts 1 if and only if the set of nodes $v$ with attribute $\attr(v) = 1$ forms a vertex cover.
    Since $E$ is not empty, this implies $\mathcal{M}(G) = 0$.
    We then prove that $H$ has a vertex cover $X$ of size at most $k$ iff $G$ has a counterfactual at distance at most $k$.
    The first direction is clear since flipping $\attr(v)$ for all nodes $v \in X$ yields a counterfactual at distance $\leq k$.
    Conversely, we show that a counterfactual at distance $k$ with edge changes can always be transformed into one at distance $\leq k$ without edge changes by setting $\attr$ to 1 for one endpoint per deleted edge. This gives a vertex cover of size at most $k$ and proves the theorem.
\end{proof}

\section{Explanations for Bounded-treewidth Graphs}
\label{sec:fpt}

The results in \Cref{sec:complexity-results} show that all considered explainability queries are hard in general.
In this section, we show that all queries become fixed-parameter tractable when parameterised by treewidth.
Our approach is to express the explainability queries in \emph{monadic second-order logic} ($\MSO_2$).
This logic extends first-order logic with variables ranging over sets of vertices or edges, allowing us to quantify over partial graphs and their completions.
By \citet{DBLP:journals/iandc/Courcelle90}'s theorem, model checking a fixed $\MSO_2$ formula is FPT, parameterised by $\tw(G)$.
Extensions of this theorem also support counting satisfying assignments and finding satisfying assignments of minimum weight \citep{DBLP:journals/jal/ArnborgLS91,DBLP:journals/dam/CourcelleMR01}.
By expressing our explainability queries in $\MSO_2$ and applying these meta-theorems, we establish that all considered problems are FPT, parameterised by $\tw(G)$.

\begin{restatable}{theorem}{fpt} \label{thm:fpt}
    For every fixed bounded AC-GNN with final bounded readout, all five explainability queries are FPT parameterised by $\tw(G)$.
\end{restatable}

\begin{proof}[Proof sketch]
    By \Cref{cor:characterisation}, the fixed GNN
    $\mathcal{M}$ is equivalent to a fixed $\GMLC$
    sentence $\varphi$.
    We express the explainability queries for $\varphi$
    in $\MSO_2$.

    We represent a graph $G_X$ by a tuple
    $X=(X_E,X_1,\ldots,X_\nrel)$, where $X_E$ specifies
    its edges and $X_i$ specifies the nodes with
    attribute $P_i$.
    Similarly, a tuple $Y=(Y_E,Y_1,\ldots,Y_\nrel)$
    represents a partial instance $S_Y$, where $Y_E$
    contains the fixed edges and $Y_i$ contains the
    nodes whose $i$-th attribute is fixed.
    We express completions using the $\MSO_2$ formula
    \begin{equation*}
        \operatorname{Comp}(X,Y) :=
        Y_E \subseteq X_E
        \land
        \bigwedge_{i=1}^\nrel
        (X_i \cap Y_i = P_i \cap Y_i).
    \end{equation*}
    Since edge-set variables range over $E(G)$,
    this captures precisely the completions relative to $G$.

    We translate $\varphi$ into a fixed $\MSO_2$ formula
    $\hat{\varphi}(X)$ that holds exactly when
    $G_X \models \varphi$.
    We can then express sufficient reasons as
    \begin{equation*}
        \operatorname{SR}_\varphi(Y) :=
        \forall X\,
        \bigl(
            \operatorname{Comp}(X,Y)
            \rightarrow
            (\varphi \leftrightarrow \hat{\varphi}(X))
        \bigr).
    \end{equation*}

    This formula allows us to check whether a given
    partial instance is sufficient (CSR), or to find
    a sufficient reason of minimum size by minimising
    $|Y_E|+\sum_i |Y_i|$ (MSR).
    We obtain an inclusion-minimal sufficient reason
    (FMSR) using the greedy deletion algorithm,
    with sufficiency checked after each deletion.
    For CC, we fix the assignment $Y_S$ and count the assignments to $X$ satisfying
    \begin{equation*}
        \operatorname{Comp}(X,Y_S)
        \land
        (\varphi \leftrightarrow \hat{\varphi}(X)).
    \end{equation*}

    Finally, for MCR, observe that every counterfactual
    at distance $k$ induces a nonsufficient partial
    instance of size $N-k$, where
    $N=|E(G)|+\nrel|V(G)|$.
    Conversely, every nonsufficient partial instance
    $S_Y$ admits a counterfactual at distance at most
    $N-|S_Y|$.
    Thus, the minimum change required is obtained by
    maximising $|Y_E|+\sum_i |Y_i|$ subject to
    $\neg\operatorname{SR}_\varphi(Y)$, or determining
    that no such partial instance exists.

    Since all formulas are fixed, the model-checking \citep{DBLP:journals/iandc/Courcelle90},
    optimisation \citep{DBLP:journals/jal/ArnborgLS91},
    and counting \citep{DBLP:journals/dam/CourcelleMR01} versions of Courcelle's
    theorem establish fixed-parameter tractability
    for all five queries, parameterised by $\tw(G)$.
\end{proof}

The proof extends to any fixed graph classifier expressible in $\MSO_2$.
Indeed, the only property of bounded AC-GNNs used in the proof is that they can be expressed by an $\MSO_2$ formula.

\Cref{thm:fpt} assumes bounded aggregation and a bounded final readout.
Bounded aggregation only considers multiplicities up to a fixed threshold. For instance, max is 1-bounded, as it assigns the same aggregate value to $\{\!\{0.2,0.2,0.1\}\!\}$ and $\{\!\{0.2,0.1\}\!\}$.
A practical example of a bounded AC-GNN architecture includes the max-pooling variant of GraphSAGE \citep{DBLP:conf/nips/HamiltonYL17}.
Other examples of bounded aggregations include max-$k$-sum as used by \citet{DBLP:conf/kr/CucalaGMK23}, which sums only the largest $k$ elements of a multiset.
Additionally, \citet[][Proposition 2.3]{DBLP:conf/nips/AhvonenHKL24} show that, in their fixed floating-point model, sum aggregation and readout are unchanged when multiplicities are capped at a sufficiently large fixed threshold. That is, using this floating-point model yields bounded aggregation and readout even for sum aggregation.

In the following, we show that AC-GNNs with unbounded aggregation can admit explanation queries that are not FPT with respect to the treewidth unless $\mathrm{FPT}=\mathrm{W}[1]$.

\begin{restatable}{theorem}{hardnessunbounded}
    \label{thm:hardness-unbounded}
    There exists an AC-GNN $\mathcal{M}$ with unbounded sum aggregation and global max pooling such that $\mathrm{CSR}_\mathcal{M}$ is co-W[1]-hard parameterised by treewidth. This holds even for simple graphs.
\end{restatable}

Intuitively, unbounded aggregations, such as sum, can compare arbitrarily large neighbourhood counts, for example, whether a vertex has more red than blue neighbours.
Since treewidth does not bound vertex degrees, these comparisons can involve arbitrarily large counts even on graphs of small treewidth.
To prove \Cref{thm:hardness-unbounded}, we use this additional expressivity to encode the \textsc{DefensiveAlliance} problem. 
Given a graph $H$ and a budget $k$, this problem asks whether there exists an alliance $X \subseteq V(H)$
of size $1 \leq |X| \leq k$ such that each node $v$ in $X$ has at least as many neighbours in $X$ (including $v$ itself) as neighbours outside $X$.
Thus, this problem requires the power to count unbounded neighbours.
As shown by \citet{DBLP:journals/dam/BliemW18}, this problem is W[1]-hard parameterised by the treewidth.

\section{Conclusion, Limitations and Future Work}
\label{sec:conclusions}

We formalised fundamental GNN explainability queries and characterised their computational complexity. All five queries are intractable in general under standard complexity assumptions, with hardness already arising for fixed bounded AC-GNNs with a final bounded readout. Thus, fixing the classifier does not eliminate the computational difficulty of explaining its predictions. Nevertheless, for every fixed GNN in this class, all five queries are fixed-parameter tractable when parameterised by the treewidth of the input graph. These results identify graph structure as a source of tractability and motivate a more fine-grained analysis of GNN explainability.

Our framework focuses on binary graph classification with Boolean node attributes. Completions and counterfactuals preserve the node set and use only edges present in the original graph. We therefore do not analyse perturbations involving node additions or deletions, edge additions, or continuous attributes.
Extending the framework to such perturbations would allow us to capture additional relevant approaches.

Further directions include investigating parameterisations by explanation size or counterfactual distance, and determining which additional structural restrictions yield tractability. Our treewidth results also leave open the development of practical algorithms: the general logical meta-theorems establish FPT guarantees but do not by themselves ensure useful running times. Designing specialised algorithms for these cases, as well as approximation methods for counting prediction-preserving completions, would help connect the complexity classification to practical explanation methods.

\subsection*{AI use statement}

In this work, we used generative AI tools to support research ideation, assist in developing and refining mathematical formulations and proofs, and identify relevant literature. We also used these tools to write, edit, and improve parts of the manuscript, such as individual paragraphs of proof text. Our use was aimed at improving the paper's structure and readability and identifying potential errors and inconsistencies.
We have critically reviewed all AI-assisted content and independently checked the mathematical arguments and cited references. We take responsibility for the final content of this work, including the text, claims, and formal results presented in the paper.





\subsection*{Reproducibility statement}
All assumptions and definitions are clearly presented in the main body. Detailed proofs for all the claims are provided in the Appendix, along with the proof sketches in the main body.



\newpage
\bibliography{references}
\bibliographystyle{iclr2027_conference}

\newpage
\appendix

\section{Expressiveness of Bounded AC-GNN Graph Classifiers}

\begin{lemma}
\label{lem:gmlc-global-normal-form}
Every $\GMLC$ sentence is equivalent to a Boolean combination
of global counting sentences of the form $\exists^{\geq p}x\,\psi(x)$ with $\psi(x) \in \GML$.
\end{lemma}

\begin{proof}
Fix a $\GMLC$ sentence $\varphi$.
Every global counting subformula is closed by the
syntax of $\GMLC$.
We can iteratively reduce the depth of global quantifiers as follows:
Choose an innermost global counting subformula $\phi = \exists^{\geq p}y\,\psi(y)$
nested inside another global counting quantifier.
Since $\phi$ has no free variables, it is either true or false in the graph.
Let $\varphi^\top$ and $\varphi^\bot$ be obtained by replacing this
occurrence of $\phi$ with the corresponding truth value.
Thus, $\varphi \equiv (\phi\land\varphi^\top) \lor (\neg \phi\land\varphi^\bot)$.
Repeating this process eliminates all nested global counting quantifiers.
Thus, we obtain an equivalent sentence of the claimed form.
\end{proof}

\characterisation*
\begin{proof}
    Fix a bounded AC-GNN $\mathcal{M}$ with $B$-bounded readout.
    By Proposition 5 of \citet{DBLP:conf/aaai/GrauFW26}, each bounded AC-GNN can only compute finitely many distinct final node feature vectors.
    Let $a_1, \dots, a_r$ be those of $\mathcal{M}$.
    For each $a_i$, choosing a classification head that predicts 1 if and only if the final state is $a_i$ yields a $\GML$ formula $\psi_i(x)$ with $G \models \psi_i(v)$ iff $h^G(v) = a_i$ by their Corollary 9.
    Since the readout is $B$-bounded, the final classification of $\mathcal{M}$ is only based on the tuple
    $(\min \{B, |\{v \in V : h^G(v) = a_i\}|)_{i=1}^r \in \{0, \dots, B\}^r$.
    For each such vector, there is a $\GMLC$ sentence accepting precisely this one:
    For $p \in \{0, \dots, B-1\}$ and $i \in \{1, \dots, r\}$, we construct the $\GMLC$ sentence $\exists^{=p}x\, \psi_i(x)$. For $p=B$, the sentence $\exists^{\geq p}x\, \psi_i(x)$ is true if and only if $|\{v \in V: h_G(v) = a_i\}| \geq B$ and hence the corresponding capped count equals $B$.
    By choosing a suitable Boolean combination of these sentences, we obtain a $\GMLC$ graph classifier that is equivalent to $\mathcal{M}$.

    Conversely, fix a $\GMLC$ graph classifier $\varphi$.
    Since $\varphi$ has no free variable, it is equivalent to a Boolean combination of
    sentences $\exists^{\geq {p_i}}x\,\psi_i(x)$ for $p_i \in \mathbb{N}$ and $\psi_i(x) \in \GML$ by \Cref{lem:gmlc-global-normal-form}.
    Let $B$ be the maximum of these counts $p_i$.
    As before, we use the correspondence between $\GML$ and bounded AC-GNNs to compute node features $h_i(v)$ with $h_i(v) = 1$ iff $G \models \psi_i(v)$ for each of these formulas $\psi_i$.
    Now, we apply a bounded sum readout to obtain the graph features
    \begin{equation*}
        h^G_i = \min \{ B, |\{ v \in V : h_i(v)=1 \}| \}.
    \end{equation*}
    Since $B$ is the maximum count used within $\varphi$ and $(h^G)_i \geq p_i$ iff $G \models \exists^{\geq p_i}x\,\psi_i(x)$,
    a suitable classification head yields a bounded AC-GNN $\mathcal{M}$ with bounded readout and $\mathcal{M}(G) = 1$ if and only if $G \models \varphi$.
    This GNN depends only on the fixed sentence, not on $G$, since we can compute $B$ directly from $\varphi$.
\end{proof}

\section{Completeness Proofs}
\label{app:completeness}
This section contains the completeness proofs for all investigated explainability queries.

\csrcompleteness*

\begin{proof}
    For membership, fix a GNN $\mathcal M$.
    If $S$ is not a sufficient reason for $G$, there exists a completion $\bar G$ of $S$
    relative to $G$ such that $\mathcal{M}(\bar G) \neq \mathcal{M}(G)$.
    Since this completion has polynomial size and can be verified in polynomial time,
    this shows that $\mathrm{CSR}_\mathcal{M} \in \coNP$.
    
    For hardness, we reduce from \textsc{Non-4-Colourability}.
    Let $H = (V, E)$ be a graph for which we want to decide \textsc{Non-4-Colourability}.
    Without loss of generality, assume that $E$ is not empty.
    We define the graph $G = (V, E, \attr_G)$ that keeps the nodes and edges from $H$
    and adds two node attributes $\attr_G(v) = (1, 1)$ for all $v \in V$.
    We denote these attributes using unary predicates $P_1(v)$ and $P_2(v)$.
    The attributes encode four distinct colours, which we define with the following $\GML$ formulas:
    \begin{equation*}
        \label{eq:colours}
        \begin{aligned}
            c_1(x) &= \neg P_1(x) \land \neg P_2(x), \quad &c_3(x) &=      P_1(x) \land \neg P_2(x), \\
            c_2(x) &= \neg P_1(x) \land      P_2(x), \quad &c_4(x) &=      P_1(x) \land      P_2(x) .
        \end{aligned}
    \end{equation*}
    That is, node $v$ has colour $i$ iff $G \models c_i(v)$.
    We construct the fixed $\GMLC$ sentence
    \begin{equation*}
        \varphi := \exists x \bigvee_{i=1}^4 \big(c_i(x) \land \exists y (E(x,y) \land c_i(y))\big).
    \end{equation*}
    Thus, $\varphi$ holds precisely when the encoded colours induce a monochromatic edge.
    By \Cref{cor:characterisation}, we fix an equivalent GNN $\mathcal{M}_\varphi$.
    Since $\attr_G$ assigns the same colour to each node and we assumed $E \neq \emptyset$,
    we have $\mathcal{M}_\varphi(G) = 1$.
    Let $S = (E, \attr_S)$ with $\attr_S(v)$ undefined for all $v \in V$.
    Since $E(S) = E$, all completions $\bar{G}$ of $S$ relative to $G$ have edge set $E(\bar{G})=E$.
    Since $S$ leaves all attributes undefined, the completions of $S$ correspond to all assignments of four colours to $V$.
    $S$ is sufficient if and only if $\mathcal{M_\varphi}(\bar{G}) = 1$ for all completions $\bar{G}$.
    By the above argument, this holds precisely if each assignment of four colours induces a monochromatic edge,
    which is equivalent to $H$ not being 4-colourable.
    The construction is polynomial and $\mathcal M_\varphi$ is fixed, establishing $\coNP$-hardness in data complexity.
\end{proof}

\msrcompleteness*

\begin{proof}
    For membership, fix a GNN $\mathcal{M}$.
    Let $(G, k)$ be the given $\textsc{MSR}_\mathcal{M}$ instance.
    Recall that $\Sigma_2^\P = \NP^\NP$ is the class of problems that can be decided in nondeterministic polynomial time,
    given access to an $\NP$ (or, equivalently, $\coNP$) oracle.
    To decide $\mathrm{MSR}_\mathcal{M}$, non-deterministically guess a partial instance $S \preceq G$ of size at most $k$,
    and use a $\mathrm{CSR}_\mathcal{M}$ oracle to check whether $S$ is sufficient.
    Since $\mathrm{CSR}_\mathcal{M} \in \coNP$ and the algorithm runs in nondeterministic polynomial time,
    this proves $\mathrm{MSR}_\mathcal{M} \in \Sigma_2^\P$.

    For hardness, we reduce from $\exists\forall$-3DNF-$\SAT$, whose instances are quantified Boolean formulas $\Psi=\exists X\forall Y\psi(X,Y)$ with exactly three literal occurrences per clause. The task is to determine whether $\Psi$ is true, that is, whether there exists an assignment $\alpha$ to $X$ such that for all assignments $\beta$ to $Y$, $\psi(\alpha, \beta)$ is true.
    As shown by \citet{DBLP:journals/tcs/Stockmeyer76}, this problem is $\Sigma_2^\P$-complete.

    Let $\Psi = \exists X \forall Y \psi(X, Y)$ be the input QBF with $\psi$ in 3-DNF.
    We construct $G_\Psi = (V, E, \attr)$ as illustrated in \Cref{fig:msr-hardness}.
    We create one vertex for each variable in $X \cup Y$, each clause in $\psi$, and each literal occurrence.
    Then, we connect every literal vertex to its variable vertex and its clause vertex.
    We set the attributes according to the following table; all unlisted attribute values are $0$.
    \begin{table}[h]
        \centering
        \caption{Definition of the node attributes of $G_\Psi$}
        \begin{tabular}{l c}
            \toprule
            Vertex                      & Attributes set to 1 \\
            \midrule
            Existential variable        & Ex, T, F            \\
            Universal variable          & Un, B               \\
            Clause                      & Cl                  \\
            Positive literal occurrence & Pos                 \\
            Negative literal occurrence & Neg                 \\
            \bottomrule
        \end{tabular}
        \label{tab:msr-attributes}
    \end{table}

    The predicates in $\mathcal{T} = \{\mathrm{Ex}, \mathrm{Un}, \mathrm{Pos}, \mathrm{Neg}, \mathrm{Cl}\}$ encode the QBF structure,
    while the remaining predicates T, F, and B encode the truth assignment to $X$ and $Y$, respectively.

    By adding a fresh universal variable $z$ and the clause $z \land z \land z$, we may assume that $\psi$ contains a clause that is true under the universal assignment $\beta = (1, \dots, 1)$ encoded by $G_\Psi$. This preserves the truth of $\Psi$, since $z$ is universal and setting $z = 0$ recovers the original formula.
    Thus, we may assume without loss of generality that the constructed MSR instance satisfies $G_\Psi \models \varphi$.

    Before we define the fixed sentence, we construct formulas for later use.
    We introduce the shortcuts $\mathrm{Var}(x) := \mathrm{Ex}(x) \lor \mathrm{Un}(x)$ describing variable vertices,
    and $\mathrm{Lit}(x) := \mathrm{Pos}(x) \lor \mathrm{Neg}(x)$ describing literal vertices.
    We further define the formula
    \begin{align*}
        \mathrm{SatLit}(x) := \;
        &\mathrm{Pos}(x) \land \exists y (E(x,y) \land (\mathrm{Ex}(y) \land \mathrm{T}(y) \lor \mathrm{Un}(y) \land \mathrm{B}(y)) )\, \lor \\
        &\mathrm{Neg}(x) \land \exists y (E(x,y) \land (\mathrm{Ex}(y) \land \mathrm{F}(y) \lor \mathrm{Un}(y) \land \lnot \mathrm{B}(y)))
    \end{align*}
    expressing that node $x$ represents a literal that is satisfied under the given variable assignment.

    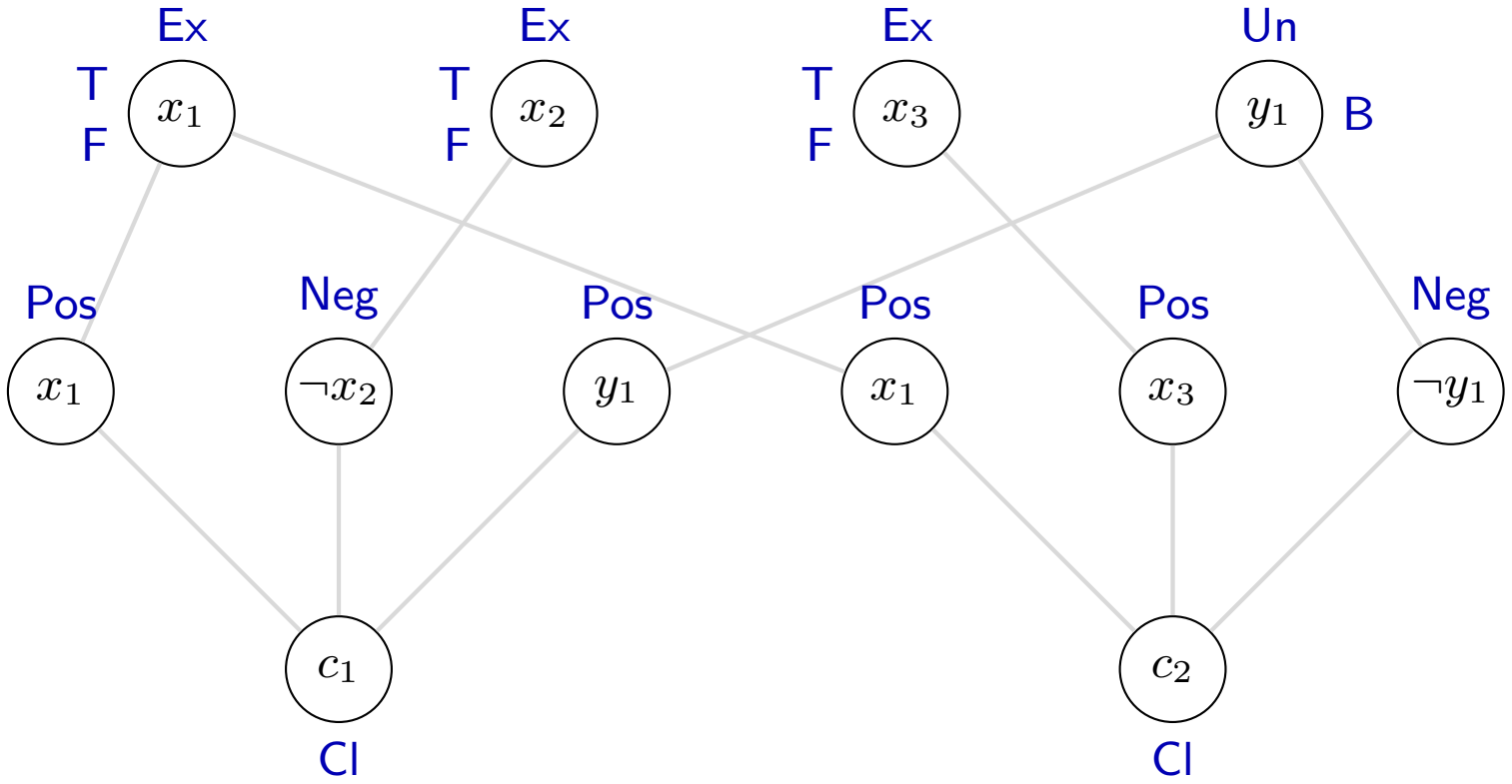
\begin{figure}[t]
        \centering
        \begin{tikzpicture}[
    x=0.8cm,
    y=0.8cm,
    font=\small,
    vertex/.style={
        draw,
        circle,
        minimum size=7mm,
        inner sep=1pt
    },
    edge/.style={
        draw=gray!30,,
        thick,
    },
    annotation/.style={
        text=blue!70!black
    }
]

\node[font=\normalsize] at (0,4.4) {
    $\Psi = \exists X\forall Y \,
    \bigl(
        (x_1 \land \neg x_2 \land y_1)
        \lor
        (x_1 \land x_3 \land \neg y_1)
    \bigr)$
};

\node[vertex] (vx1) at (-4.5,2.8) {$x_1$};
\node[vertex] (vx2) at (-1.5,2.8) {$x_2$};
\node[vertex] (vx3) at ( 1.5,2.8) {$x_3$};
\node[vertex] (vy1) at ( 4.5,2.8) {$y_1$};

\node[vertex] (lx1a) at (-5.5,0.5) {$x_1$};
\node[vertex] (lnx2) at (-3.2,0.5) {$\neg x_2$};
\node[vertex] (ly1)  at (-0.9,0.5) {$y_1$};

\node[vertex] (lx1b) at ( 1.4,0.5) {$x_1$};
\node[vertex] (lx3)  at ( 3.7,0.5) {$x_3$};
\node[vertex] (lny1) at ( 6.0,0.5) {$\neg y_1$};

\draw[edge] (vx1) -- (lx1a);
\draw[edge] (vx1) -- (lx1b);

\draw[edge] (vx2) -- (lnx2);
\draw[edge] (vx3) -- (lx3);

\draw[edge] (vy1) -- (ly1);
\draw[edge] (vy1) -- (lny1);

\node[vertex] (c1) at (-3.2,-1.8) {$c_1$};
\node[vertex] (c2) at ( 3.7,-1.8) {$c_2$};

\node[annotation, below=0mm of c1] {$\mathsf{Cl}$};
\node[annotation, below=0mm of c2] {$\mathsf{Cl}$};

\draw[edge] (lx1a) -- (c1);
\draw[edge] (lnx2) -- (c1);
\draw[edge] (ly1)  -- (c1);

\draw[edge] (lx1b) -- (c2);
\draw[edge] (lx3)  -- (c2);
\draw[edge] (lny1) -- (c2);

\node[annotation, above=0mm of vx1] {$\mathsf{Ex}$};
\node[annotation, above=0mm of vx2] {$\mathsf{Ex}$};
\node[annotation, above=0mm of vx3] {$\mathsf{Ex}$};
\node[annotation, above=0mm of vy1] {$\mathsf{Un}$};

\node[annotation, left=0mm of vx1, yshift=+2mm] {$\mathsf{T}$};
\node[annotation, left=0mm of vx1, yshift=-2mm] {$\mathsf{F}$};

\node[annotation, left=0mm of vx2, yshift=+2mm] {$\mathsf{T}$};
\node[annotation, left=0mm of vx2, yshift=-2mm] {$\mathsf{F}$};

\node[annotation, left=0mm of vx3, yshift=+2mm] {$\mathsf{T}$};
\node[annotation, left=0mm of vx3, yshift=-2mm] {$\mathsf{F}$};

\node[annotation, right=0mm of vy1] {$\mathsf{B}$};

\node[annotation, above=0mm of lx1a] {$\mathsf{Pos}$};
\node[annotation, above=0mm of lnx2] {$\mathsf{Neg}$};
\node[annotation, above=0mm of ly1]  {$\mathsf{Pos}$};

\node[annotation, above=0mm of lx1b] {$\mathsf{Pos}$};
\node[annotation, above=0mm of lx3]  {$\mathsf{Pos}$};
\node[annotation, above=0mm of lny1] {$\mathsf{Neg}$};

\end{tikzpicture}
        \caption{
            Illustration of the graph encoding used in the
            $\Sigma_2^\P$-hardness proof for minimum sufficient reasons in \Cref{thm:msr-completeness}.
            Vertices represent variables, literal occurrences, and clauses.
            Each literal vertex is connected to its corresponding variable
            and clause vertices. Blue labels indicate node attributes
            set to $1$ in the constructed graph.
            The auxiliary clause $z \land z \land z$ is omitted for readability.
        }
    \end{figure}

    We now construct the fixed $\GMLC$ sentence $\varphi := \varphi_1 \land \varphi_2 \land \varphi_3 \land \varphi_4$ as follows:
    \begin{align*}
        \varphi_1 &:= \forall x\, \left(\bigl( \bigvee_{P \in \mathcal{T}} P(x)\bigr) \land \bigl(\bigwedge_{P \neq Q \in \mathcal{T}} (\neg P(x) \lor \neg Q(x)) \bigr)\right) \\
        \varphi_2 &:= \forall x\, (\mathrm{Lit}(x) \rightarrow \exists y\, (E(x,y) \land \mathrm{Var}(y)) \land \exists y\, (E(x,y) \land \mathrm{Cl}(y))) \\
        \varphi_3 &:= \forall x\, (\mathrm{Ex}(x) \rightarrow \mathrm{T}(x) \lor \mathrm{F}(x)) \\
        \varphi_4 &:= \exists x\, (\mathrm{Cl}(x) \land \exists^{\geq 3} y\, (E(x,y) \land \mathrm{SatLit}(y))).
    \end{align*}
    Intuitively, the sentences express the following:
    $\varphi_1$ ensures that each node has exactly one of the structure attributes in $\mathcal{T}$.
    $\varphi_2$ ensures that each literal-node is both connected to a variable-node and to a clause-node.
    $\varphi_3$ ensures that each existential node must satisfy T or F, and thereby enforces that each sufficient reason assigns a truth value to each existential variable.
    Finally, $\varphi_4$ ensures that there exists one clause-node that is connected to three satisfied literals, i.e., there is one satisfied clause in the DNF.

    Let $S_0 = (E, \attr_0)$ be the partial instance that fully specifies all attributes in $\mathcal{T}$ at every vertex, including their zero values.
    The remaining attributes T, F, and B are unspecified.
    Every sufficient reason must contain all specifications of $\attr_0$, as leaving any value for an attribute in $\mathcal{T}$ unspecified allows a completion that contradicts $\varphi_1$.
    Analogously, every sufficient reason must specify the entire edge set $E$; otherwise, we would have a completion contradicting $\varphi_2$.
    Moreover, $\varphi_3$ requires every sufficient reason to specify at least one of T or F to 1 at each existential vertex.
    Consequently, every sufficient reason has size at least $k := |S_0| + |X|$, and one of size $k$ consists exactly of $S_0$ and one truth assignment per existential variable. In particular, a sufficient reason of size $k$ fixes no $B$-values.
    We will now show that there is a sufficient reason of size $k$ if and only if $\Psi$ is true.

    Suppose that $S$ is a sufficient reason of size $k$.
    Its choices for T and F define an assignment $\alpha$ to $X$.
    For any assignment $\beta$ to $Y$, consider the completion $\bar G$ of $S$ that sets all unspecified T/F values to 0,
    the B attribute of universal nodes according to $\beta$, and the B attribute of all other nodes to 0.
    Since $S$ is sufficient, $\bar{G} \models \varphi$.
    In this completion, $\mathrm{SatLit}$ holds exactly at the literal vertices whose literals are true under $(\alpha,\beta)$. 
    As each clause vertex has exactly three literal neighbours, $\varphi_4$ implies $\psi(\alpha,\beta)$.
    Since $\beta$ was arbitrary, $\Psi$ is true.

    Conversely, suppose that $\Psi$ is true with assignment $\alpha$ to $X$.
    Extend $S_0$ by fixing T to 1 for all existential vertices $v$ with $\alpha(v) = 1$ and fixing F to 1 for all existential vertices with $\alpha(v) = 0$.
    The resulting partial instance $S$ has size $k$.
    Let $\bar{G}$ be any completion of $S$ relative to $G$.
    By construction of $S_0$, $\bar{G} \models \varphi_1 \land \varphi_2 \land \varphi_3$.
    Let $\beta$ be the $Y$-assignment induced by $\bar{G}$.
    Since $\psi(\alpha, \beta)$ is true, one clause is satisfied. That is, the three contained literals are true under assignment $\alpha, \beta$.
    Their corresponding vertices in $\bar{G}$ satisfy SatLit.
    T, F attributes on non-existential vertices and B attributes on non-universal nodes do not influence the truth of $\varphi$.
    Additional true values of T and F can only make more literal nodes satisfy SatLit.
    Thus $\bar{G} \models \varphi_4$. Since $\bar{G}$ was an arbitrary completion, this proves that $S$ is a sufficient reason of size $k$.

    We have shown that $\Psi$ is true if and only if $G_\Psi$ has a sufficient reason of size $k$.
    The construction is polynomial and $\mathcal M_\varphi$ is fixed, establishing $\Sigma_2^\P$-hardness in data complexity.
\end{proof}

\fmsrcompleteness*

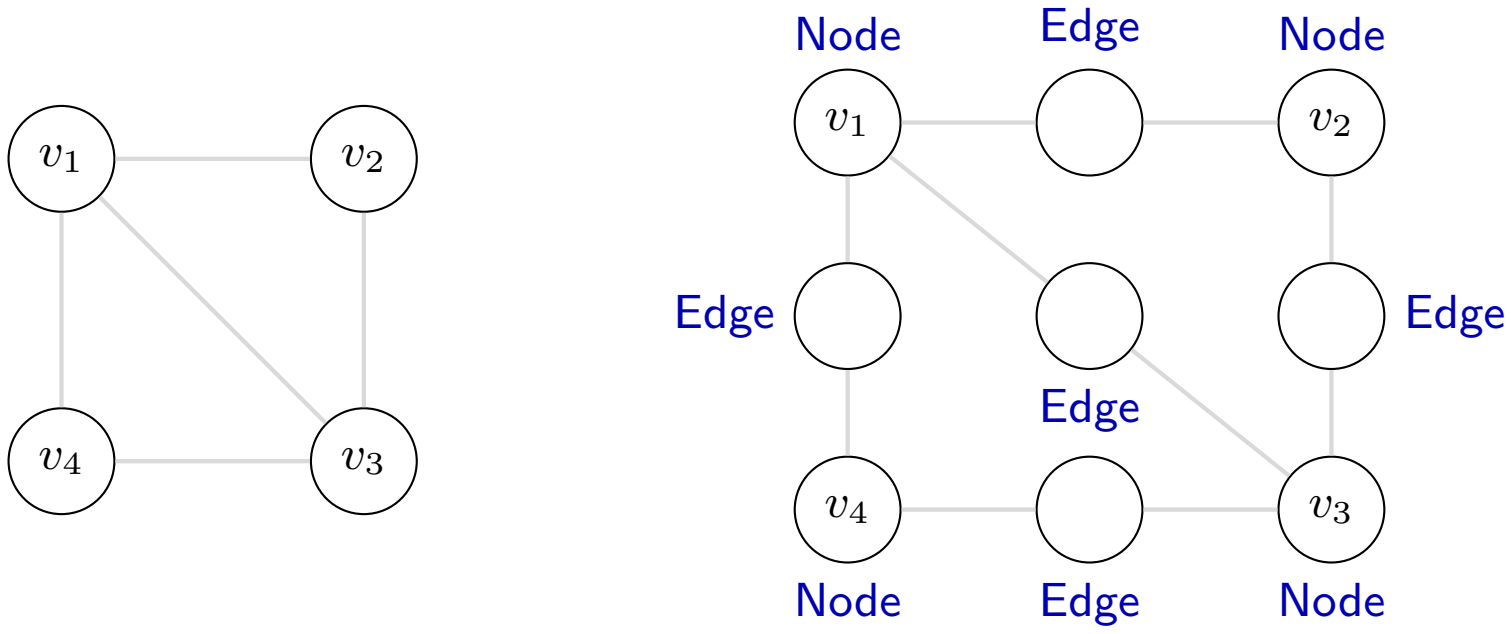
\begin{figure}[t]
    \centering
    \begin{tikzpicture}[
    x=0.8cm,
    y=0.8cm,
    font=\small,
    vertex/.style={
        draw,
        circle,
        minimum size=7mm,
        inner sep=1pt
    },
    edge/.style={
        draw=gray!30,
        thick
    },
    annotation/.style={
        text=blue!70!black
    }
]

\node[vertex] (u1) at (-5.5, 1.5) {$v_1$};
\node[vertex] (u2) at (-3.0, 1.5) {$v_2$};
\node[vertex] (u3) at (-5.5,-1.0) {$v_4$};
\node[vertex] (u4) at (-3.0,-1.0) {$v_3$};

\draw[edge] (u1) -- (u2);
\draw[edge] (u1) -- (u3);
\draw[edge] (u2) -- (u4);
\draw[edge] (u3) -- (u4);
\draw[edge] (u1) -- (u4);

\node[vertex] (v1) at (1.0, 1.8) {$v_1$};
\node[vertex] (v2) at (5.0, 1.8) {$v_2$};
\node[vertex] (v3) at (1.0,-1.4) {$v_4$};
\node[vertex] (v4) at (5.0,-1.4) {$v_3$};

\node[vertex] (e12) at (3.0, 1.8) {};
\node[vertex] (e13) at (1.0, 0.2) {};
\node[vertex] (e24) at (5.0, 0.2) {};
\node[vertex] (e34) at (3.0,-1.4) {};
\node[vertex] (e14) at (3.0, 0.2) {};

\node[annotation, above=0mm of v1] {$\mathsf{Node}$};
\node[annotation, above=0mm of v2] {$\mathsf{Node}$};
\node[annotation, below=0mm of v3] {$\mathsf{Node}$};
\node[annotation, below=0mm of v4] {$\mathsf{Node}$};

\node[annotation, above=0mm of e12] {$\mathsf{Edge}$};
\node[annotation, left=0mm of e13]  {$\mathsf{Edge}$};
\node[annotation, right=0mm of e24] {$\mathsf{Edge}$};
\node[annotation, below=0mm of e34] {$\mathsf{Edge}$};
\node[annotation, below=0mm of e14] {$\mathsf{Edge}$};

\draw[edge] (v1) -- (e12);
\draw[edge] (e12) -- (v2);

\draw[edge] (v1) -- (e13);
\draw[edge] (e13) -- (v3);

\draw[edge] (v2) -- (e24);
\draw[edge] (e24) -- (v4);

\draw[edge] (v4) -- (e34);
\draw[edge] (e34) -- (v3);

\draw[edge] (v1) -- (e14);
\draw[edge] (e14) -- (v4);

\end{tikzpicture}
    \caption{
        Illustration of the structure for the proof of \Cref{thm:fmsr-completeness}.
        Left: an input graph $H$.
        Right: the incidence graph of $H$ used in the reduction.
        Original nodes become vertices labelled by the attribute $\mathsf{Node}$,
        original edges become vertices labelled by the attribute $\mathsf{Edge}$,
        and adjacency in the right-hand graph encodes incidence in $H$.
    }
    \label{fig:proof-illustration}
\end{figure}

\begin{proof}
    For membership, fix a GNN $\mathcal{M}$.
    Given a graph $G = (V, E, \attr)$, we initialise $S = (E, \attr)$.
    Then, we iteratively loop over the edges and attribute values and use a $\mathrm{CSR}_\mathcal{M}$ oracle to check whether they can be removed or replaced with $\bot$, respectively.
    Since $\mathrm{CSR}_\mathcal{M}$ is in $\coNP$, we can do this by querying the complement oracle and then inverting the answer.
    Finally, we return the obtained partial instance $S^*$.
    The algorithm preserves sufficiency at every iteration, so $S^*$ is sufficient.
    Moreover, once removing an entry breaks sufficiency, removing further entries cannot restore sufficiency.
    Thus, $S^*$ is inclusion-minimal.
    The algorithm runs in polynomial time. Thus, $\mathrm{FMSR}_\mathcal{M} \in \FP^\NP$.

    For hardness, we show that we can simulate any $\NP$ oracle using the answer of an FMSR oracle.
    More specifically, we reduce from \textsc{Non-4-Colourability} similar to \Cref{thm:csr-completeness}.
    The added difficulty is that the reduction must work for an arbitrary minimal sufficient reason returned by the FMSR oracle.

    Let $H = (V_H, E_H)$ be a graph for which we want to decide \textsc{Non-4-Colourability}.
    Without loss of generality, we assume that $E_H$ is not empty.
    We define the graph $G = (V, E, \attr_G)$ with node set $V = V_H \cup V_E$,
    where $V_E = \{v_e : e \in E_H\}$ contains one vertex for each edge in $E_H$.
    Each edge-vertex $v_e \in V_E$ is connected to the two endpoints of the edge $e$ it represents,
    i.e., $E = \{\{u, v_e\}, \{v_e, w\} : e=uw \in E_H\}$.
    We use four attributes $(\mathrm{Node}, \mathrm{Edge}, P_1, P_2)$ to encode the instance structure and four node colours.
    We set $\attr_G(v)=(1,0,0,0)$ for all $v \in V_H$ and $\attr_G(v)=(0,1,0,0)$ for all $v \in V_E$.
    Thus, the node attributes of $G$ mark the node and edge vertices, and assign the same colour to all vertices.
    See \Cref{fig:proof-illustration} for an illustration.

    We construct the fixed $\GMLC$ sentence $\varphi := \varphi_1 \land \varphi_2 \land \varphi_3$ with
    \begin{equation*} \label{eq:fmsr-hardness}
        \begin{aligned}
        \varphi_1 &= \forall x\, \bigl((\mathrm{Node}(x) \lor \mathrm{Edge}(x)) \land \lnot (\mathrm{Node}(x) \land \mathrm{Edge}(x))\bigr) \\
        \varphi_2 &= \forall x\, \bigl(\mathrm{Edge}(x) \rightarrow \exists^{\geq2} y\, E(x,y) \bigr) \\
        \varphi_3 &=  \exists x\, \Bigl( \mathrm{Edge}(x) \land \bigvee_{i=1}^4 \exists^{\geq2} y\, ( E(x,y) \land c_i(y)) \Bigr),
        \end{aligned}
    \end{equation*}
    where $c_i$ is defined as in \Cref{eq:colours}.
    Since we assumed $E \neq \emptyset$, we have $\mathcal{M}_\varphi(G) = 1$.
    
    Let $S_0 = (E, \attr_0)$ with $\attr_0(v) = (1,0,\bot,\bot)$ for all $v \in V_H$ and
    $\attr_0(v) = (0,1,\bot,\bot)$ for all $v \in V_E$.
    Thus, $S_0$ fully specifies the edges and Node/Edge attributes while leaving all colour attributes unspecified.
    This implies that the completions of $S_0$ correspond precisely to all assignments of four colours to $V$.
    We have $\bar{G} \models \varphi_1 \land \varphi_2$ for all completions $\bar{G}$
    as all completions match the graph structure and Node/Edge attributes of $G$.
    Since edge-vertices are only connected to node-vertices, the colours of edge-vertices do not influence the evaluation of $\varphi_3$.
    Hence, $\bar{G} \models \varphi_3$ for all completions $\bar{G}$ iff each assignment of four colours 
    creates nodes $(u, v_e, w) \in V_H \times V_E \times V_H$ with $e = uw \in E_H$ and $c_i(u) \leftrightarrow c_i(w)$ for all $i$.
    This shows that $S_0$ is sufficient if and only if $H$ is not 4-colourable.

    Each sufficient reason for $G$ must completely specify the Node and Edge attributes,
    since otherwise, there would be a completion that contradicts $\varphi_1$.
    Moreover, each sufficient reason must contain all edges,
    because otherwise, there would be a completion with an edge-vertex of degree $<2$, contradicting $\varphi_2$.
    This shows that $S_0$ is the \emph{unique} minimal sufficient reason iff $H$ is not 4-colourable.
    Hence, we can use an $\mathrm{FMSR}_{\mathcal{M}_\varphi}$ oracle to decide \textsc{Non-4-Colourability} as follows:
    For an arbitrary valid oracle answer $S^*$, return that $H$ is not 4-colourable iff $S^* = S_0$.
    By flipping the answer, we can also decide \textsc{4-Colourability}.
    Hence, the FMSR oracle can simulate an $\NP$ oracle and therefore every computation in $\FP^\NP$, establishing hardness.
\end{proof}

\countcompleteness*
\begin{proof}
    For membership, fix a GNN $\mathcal{M}$.
    Given a graph $G$ and a partial instance $S \preceq G$, nondeterministically guess a completion $\bar{G}$ of $S$ relative to $G$.
    If $\mathcal{M}(\bar{G}) = \mathcal{M}(G)$, accept it.
    The number of accepting computations equals the number of label-preserving completions.

    For hardness, we reduce from $\#$\textsc{IndependentSet} similar to \citet{DBLP:conf/aaai/KulaKWWK26}.
    Let $H = (V, E)$ be the graph for which we want to count the number of independent sets.
    Define the graph $G = (V, E, \attr)$ with $\attr(v) = 0$ for all $v \in V$,
    and construct the $\GMLC$ sentence
    \begin{equation*}
        \varphi = \lnot \exists x \, \bigl(P(x) \land \exists y\, (E(x,y) \land P(y))\bigr).
    \end{equation*}

    Let $S = (E, \attr_S)$ be the partial instance that specifies all edges but no attribute value.
    The completions $\bar{G} = (V, E, \attr_{\bar G})$ of $S$ with $\mathcal{M}_\varphi(\bar{G}) = 1$ correspond precisely to independent sets $X = \{v \in V: \attr_{\bar G}(v) = 1\}$.
    Hence, the result of $\mathrm{CC}_{\mathcal{M}_\varphi}(G, S)$ equals the number of independent sets in $H$.
    The construction is polynomial and $\mathcal{M}_\varphi$ is fixed, establishing $\#\P$-hardness in data complexity.
%
%
\end{proof}

\mcrcompleteness*
\begin{proof}
    For membership, fix a GNN $\mathcal{M}$.
    Suppose there is a counterfactual $G'$ at distance $k$.
    Then, $G'$ is a witness that can be verified in polynomial time, as we can check $E(G') \subseteq E(G)$, $d(G, G') \leq k$, and $M(G') \neq M(G)$ in polynomial time.
    Thus, $\mathrm{MCR}_\mathcal{M} \in \NP$.

    For hardness, we reduce from \textsc{VertexCover}.
    Let $H = (V, E)$ be a graph and $k \in \mathbb{N}$.
    We may assume without loss of generality that $E$ is not empty since otherwise, there is a trivial empty vertex cover.
    Let $G = (V, E, \attr_G)$ with a single attribute $\attr_G(v) = 0$ for all $v \in V$ that is represented by the predicate $P$.
    We construct the fixed $\GMLC$ sentence 
    \begin{align*} \label{eq:mcr-sentence}
        \varphi:= \neg\exists x\left( \neg P(x)\land \exists y\bigl(E(x,y)\land\neg P(y)\bigr) \right).
    \end{align*}
    For each graph $G' = (V, E', \attr')$ it holds $G' \models \varphi$ iff the set $X = \{v \in V : \attr'(v) = 1\}$ is a vertex cover in $G'$.
    Hence, we know that $\mathcal{M}_\varphi(G) = 0$ because of the assumption that $E$ is not empty.

    Suppose that there exists a graph $G' = (V, E', \attr')$ with $E' \subseteq E$, $d(G, G') \leq k$, and $\mathcal{M}_\varphi(G') = 1$.
    Each removed edge can be covered by flipping the node attribute of one adjacent node to 1.
    Thus, we obtain a vertex cover $X$ of $H$ with $|X| \leq k$ by selecting each node $v$ with $\attr'(v) = 1$ and one arbitrary endpoint of each $e \in E \setminus E'$.

    Conversely, suppose that $H$ has a vertex cover $X \subseteq V$ of size at most $k$.
    The graph $G' = (V, E, \attr')$ with $\attr'(v) = 1$ iff $v \in X$ satisfies $G' \models \varphi$ by construction of $\varphi$.
    Since $E(G') \subseteq E(G)$, $d(G, G') \leq k$, and $\mathcal{M}_\varphi(G') = 1$, this shows that we can flip the decision of $\mathcal{M}_\varphi$ on $G$ with at most $k$ changes.
    The construction is polynomial and $\mathcal{M}_\varphi$ is fixed, establishing $\NP$-hardness in data complexity.
\end{proof}

\section{FPT Results for Bounded Treewidth}
\label{app:fpt}

In this section, we formulate all explainability queries in monadic second-order logic ($\MSO$).
This allows us to apply different versions of Courcelle's theorem \citep{DBLP:journals/iandc/Courcelle90},
proving that they are FPT parameterised by $\tw(G)$.

\fpt*
\begin{proof}
Fix a GNN $\mathcal{M}$ together with an equivalent $\GMLC$ sentence $\varphi$ using predicate symbols $E, P_1, \dots, P_\nrel$.
Let $G = (V, E, (P_1)_G, \dots, (P_\nrel)_G)$ be the input graph with $n = |V|$ vertices.
We use standard $\MSO_2$ with vertex-set variables ranging over subsets of vertices and edge-set variables ranging over subsets of edges.

Let $X = (X_E, X_1, \dots, X_\nrel)$ be a tuple with edge-set variable $X_E$ and vertex-set variables $X_i$.
An assignment to $X$ is a tuple $A = (A_E, A_1, \dots, A_\nrel)$ with $A_E \subseteq E$ and $A_i \subseteq V$ for all $i$.
This assignment represents the graph $G_A := (V, A_E, A_1, \dots, A_m)$.
Conversely, every graph $H$ with node set $V(H) = V$ and edge set $E(H) \subseteq E$ is represented by a variable assignment to $X$. 
Thus, we have a bijection between such graphs and variable assignments to $X$.
%
Similarly, let $Y = (Y_E, Y_1, \dots, Y_\nrel)$ be a tuple with edge-set variable $Y_E$ and vertex-set variables $Y_i$.
Each assignment $B = (B_E, B_1, \dots, B_\nrel)$ represents a partial instance
$S_B = (B_E, \attr_B)$ specifying the edges in $B_E$ and fixing the value of $P_i(v)$ to its value in $G$ whenever $v \in B_i$.
More formally,
\begin{equation*}
    \attr^B_i(v) = \begin{cases}
        \bot & \text{if } v \notin B_i \\
        0    & \text{if } v \in B_i \setminus (P_i)_G \\
        1    & \text{if } v \in B_i \cap (P_i)_G
    \end{cases}.
\end{equation*}
As before, we have a bijection between partial instances $S_B \preceq G$ and variable assignments $B$ to $Y$.
We define the size of $B$ as $w(B) := |B_E| + \sum_{i=1}^{m} |B_i| $.

Next, we will express $\mathcal{M}(G) = \mathcal{M}(G_A)$ in $\MSO_2$.
For this, we need a formula $\hat{\varphi}(X)$ that depends only on $\varphi$, such that for all variable assignments $A$, we have
\begin{equation} \label{eq:phihat}
    G \models \varphi \leftrightarrow \hat{\varphi}(A) \Longleftrightarrow \mathcal{M}(G) = \mathcal{M}(G_A).
\end{equation}
Hence, $\hat{\varphi}(X)$ must satisfy $G \models \hat\varphi(A)$ iff $G_A \models \varphi$.
To obtain $\hat\varphi$, we replace
each occurrence of $P_i(x)$ with $x \in X_i$ and $E(x,y)$ with $\{x,y\} \in X_E$.
First, we show that for $\GML$ formulas $\psi(x)$ and their translation $\hat\psi(X, x)$, we have $G \models \hat\psi(A, v)$ iff $G_A \models \psi(v)$ for all assignments $A$ and all vertices $v$.
For atomic formulas $\psi(x) = P_i(x)$, we have
\begin{equation*}
    G \models \hat{\psi}(A, v) \Leftrightarrow v \in A_i \Leftrightarrow G_A \models P_i(v) .
\end{equation*}
Assume that the equivalence $G \models \hat{\psi}'(A, v)$ iff $G_A \models \psi'(v)$ holds for every assignment $A$ and every vertex $v \in V$.
For guarded quantification $\psi(x) = \exists^{\geq p} y (E(x,y) \land \psi'(y))$, we get
\begin{align*}
    G \models \hat\psi(A, v) 
    &\Leftrightarrow |\{w \in V : \{v,w\} \in A_E \text{ and } G_A \models \psi'(w) \}| \geq p \\
    &\Leftrightarrow |\{ w \in V : G_A \models E(v,w) \text{ and } G_A \models \psi'(w) \}| \geq p\\
    &\Leftrightarrow |\{ w \in V : G_A \models E(v,w) \land \psi'(w) \}| \geq p \\
    &\Leftrightarrow G_A \models \psi(v) .
\end{align*}
For logical connectives $\land$ and $\neg$, the equivalence follows immediately.
By \Cref{lem:gmlc-global-normal-form}, we may assume without loss of generality that there is no nested global quantification.
Thus, global quantification is always of the form $\varphi = \exists^{\geq p} x\, \psi(x)$ with $\psi \in \GML$.
It holds
\begin{equation*}
    G \models \hat\varphi(A) \Leftrightarrow
    |\{ v \in V : G \models \hat\psi(A, v) \}| \geq p \Leftrightarrow
    |\{ v \in V : G_A \models \psi(v) \}| \geq p \Leftrightarrow
    G_A \models \varphi,
\end{equation*}
while $\land$ and $\neg$ again follow directly.
This shows that \Cref{eq:phihat} indeed holds.

Define
\begin{align*}
    \operatorname{Comp}(X,Y) := Y_E \subseteq X_E \land \bigwedge_{i=1}^\nrel \forall x \bigl( x \in Y_i \rightarrow (x \in X_i \leftrightarrow P_i(x)) \bigr).
\end{align*}
Let $A, B$ be variable assignments to $X$ and $Y$, respectively.
Since each assignment $A$ satisfies $A_E \subseteq E$, we have $G \models \operatorname{Comp}(A, B)$ if and only if $G_A$ is a completion of $S_B$ relative to $G$.


We encode sufficiency with the following formula:
\begin{equation*}
    \operatorname{SR}_{\varphi}(Y):= \forall X\, \bigl(\operatorname{Comp}(X,Y) \rightarrow (\varphi \leftrightarrow \hat{\varphi}(X))\bigr),
\end{equation*}
where $\forall X$ quantifies all components of $X$. By the bijection between variable assignments and graphs, this therefore quantifies over attributed graphs $H$ with node set $V(H)=V$ and edge set $E(H) \subseteq E$.
Hence, $G \models \operatorname{SR}_\varphi(B)$ if and only if $S_B$ is a sufficient reason for $G$ with respect to $\varphi$.

To analyse the parameterised complexity, we first compute a tree decomposition of $G$ of width $\tw(G)$ in time $g(\tw(G))\,n$, for some computable function $g$.
The formulas, $\operatorname{SR}_\varphi$ and $\hat \varphi$ are fixed $\MSO_2$ formulas whose size depends only on $|\varphi|$.
It directly follows that we can \emph{check sufficiency} of a given partial instance $S_B \preceq G$
by checking $G \models \operatorname{SR}_\varphi(B)$.
By \citet[][Theorem 7.11]{DBLP:books/sp/CyganFKLMPPS15},
we can evaluate $G \models \operatorname{SR}_{\varphi}(B)$ in time
$f(|\varphi|, \tw(G)) n$ for some computable function $f$.
Hence, $\mathrm{CSR}_\mathcal{M}$ is FPT parameterised by $\tw(G)$.
To determine the size of a \emph{minimum sufficient reason}, we can equivalently
minimise $w(B)$ subject to $G \models \operatorname{SR}_\varphi(B)$.
Since the weight function is linear,
by the optimisation version of Courcelle's theorem \citep[][see \citealp{DBLP:books/sp/CyganFKLMPPS15}, Theorem 7.12]{DBLP:journals/jal/ArnborgLS91}, we can find this minimum in time
$f(|\varphi|, \tw(G)) n$ for some computable function $f$.
Hence, $\mathrm{MSR}_\mathcal{M}$ is FPT parameterised by $\tw(G)$.
To \emph{find minimal sufficient reasons}, we use the greedy deletion algorithm from \Cref{thm:fmsr-completeness}.
Since the $\mathrm{CSR}_\mathcal{M}$ oracle runs in FPT time and the algorithm needs at most $|E| + \nrel|V|$ iterations, this shows that $\mathrm{FMSR}_\mathcal{M}$ is FPT parameterised by $\tw(G)$.

To \emph{count prediction-preserving completions} of $S$, we expand $G$ with unary predicates $F_E$, $F_1, \dots, F_\nrel$. Here, $F_E$ marks the edges in $E_S$, and $F_i$ marks the vertices whose $i$-th attribute is specified by $S$. We denote the expanded structure by $G^S$, and write $F = (F_E, F_1, \dots, F_\nrel)$.
We define the fixed $\MSO_2$ formula
\begin{equation*}
    \Phi(X) := \operatorname{Comp}_F(X) \land \bigl( \varphi \leftrightarrow \hat{\varphi}(X) \bigr),
\end{equation*}
where $\operatorname{Comp}_F(X)$ is obtained from $\operatorname{Comp}(X,Y)$ by replacing the variables in $Y$ with the corresponding predicates in $F$.
By the bijection $A \leftrightarrow G_A$, the assignments to $X$ satisfying $\Phi(X)$ in $G^S$ correspond precisely to the prediction-preserving completions of $S$ relative to $G$. The predicates in $F$ are part of the input structure, so only assignments to $X$ are counted.
Adding unary predicates does not change treewidth. Hence, the $\MSO_2$ counting theorem of \citet[][Theorem 32]{DBLP:journals/dam/CourcelleMR01} computes the desired count in time $f(|\varphi|,\operatorname{tw}(G)) \cdot n^{O(1)}$
for some computable function $f$. Since $\varphi$ is fixed, $\mathrm{CC}_{\mathcal{M}}$ is FPT parameterised by $\tw(G)$.

To determine the \emph{minimum change required} to flip the GNN prediction, we use the correspondence between non-sufficient partial instances and counterfactuals.
Let $N:= |E| + \nrel |V|$ be the number of elements in $G$ that can be specified.
By definition, each non-sufficient partial instance of size $k$ has a counterfactual at distance at most $N-k$ as a completion.
Conversely, every counterfactual at distance $k$ induces a non-sufficient partial instance of size $N-k$ that fixes everything except the $k$ changes.
Thus, we can minimise the change required to flip the GNN prediction by maximising the size of a non-sufficient partial instance.
If no assignment to $Y$ satisfies $\lnot \operatorname{SR}_\varphi(Y)$ in $G$, no counterfactual exists.
Otherwise, compute
\begin{equation*}
    K:= \max \{w(B) : G \models \neg \operatorname{SR}_{\varphi}(B)\} .
\end{equation*}
As argued before, we can compute $K$ (or get the answer that no satisfying assignment exists) in time $f(|\varphi|, \tw(G))n$ for some computable function $f$.
Then, the minimum number of changes required to flip the prediction is $N - K$.
Hence, $\mathrm{MCR}_\mathcal{M}$ is FPT parameterised by $\tw(G)$.
\end{proof}

\hardnessunbounded*

\begin{proof}
    We reduce \textsc{DefensiveAlliance} to the complement of CSR.
    An instance of \textsc{DefensiveAlliance}
    consists of a graph $H=(V_H, E_H)$ and a budget $k \in \mathbb{N}$, and the question is whether there exists a set $X \subseteq V_H$ with $1 \leq |X| \leq k$ and $|(N_H(v) \cup \{v\}) \cap X| = |N_H(v) \cap X| + 1 \geq |N_H(v) \setminus X|$ for all $v \in X$.
    As shown by \citet{DBLP:journals/dam/BliemW18}, this problem is W[1]-hard, parameterised by the treewidth.

    We assume without loss of generality that $k < |V_H|$ and $H$ has no isolated vertices.
    Otherwise, we have a trivial yes-instance.
    We construct the graph $G$ as follows: We keep the original vertices and edges from $H$.
    Then, we add $k$ new isolated budget vertices, and one vertex $z$ connected to all original and budget vertices.
    To distinguish the vertex types, we attach three leaves to each original vertex, four leaves to each budget vertex, and five leaves to $z$.

    We define the partial instance $S$ fixing all edges except for exactly one leaf-attachment edge per original vertex.
    Then the completions of $S$ relative to $G$ correspond bijectively to all subsets of original vertices,
    where we consider all nodes with exactly three attached leaves to be in the candidate alliance.

    We construct a fixed GNN using the logic $K^\#$ of \citet{DBLP:conf/ijcai/NunnSST24}.
    This logic uses the counting operator $\#\varphi$ that denotes the number of neighbours satisfying $\varphi$,
    and linear inequalities between such counts.
    As shown by the authors, formulas in this logic can be expressed by an unbounded sum-aggregation GNN.
    
    We first identify leaves by $L := (\#\top = 1)$
    and define $T_i := (\#L = i)$ for $i \in \{2,3,4,5\}$.
    By construction, $T_2$ and $T_3$ identify original
    vertices outside and inside the candidate alliance,
    respectively, while $T_4$ identifies budget vertices
    and $T_5$ identifies the global vertex.
    We now define $V := T_3 \land (\#T_2 > \#T_3 + 1)$. Thus, an original vertex satisfies $V$
    precisely if it belongs to the candidate alliance but violates the defensive-alliance condition.
    Note that this formula compares unbounded neighbour counts, which is not possible in $\GML$ in general.
    Finally, consider the formula
    \begin{equation*}
        \varphi := T_5 \land (\#T_3 \geq 1) \land (\#T_3 \leq \#T_4) \land (\#V = 0) .
    \end{equation*}
    Since $z$ is the only vertex satisfying $T_5$, $\varphi$ can only hold at $z$.
    At $z$, the first two inequalities ensure that the
    candidate alliance is nonempty and contains at most
    $k$ vertices, while the last condition ensures that
    every selected vertex satisfies the defensive-alliance
    condition.
    
    By the correspondence between $K^\#$ and
    sum-aggregation GNNs, there exists a fixed GNN
    computing $\varphi$ at each vertex. Using max pooling,
    we obtain a graph classifier $\mathcal M$.
    Since all original vertices satisfy $T_3$ in $G$ and $k < |V_H|$, we know that $\mathcal{M}(G) = 0$. Further, for all completions $\bar G$ of $S$ we have $\mathcal M(\bar G)=1$ if and only if the selected
    vertices form a nonempty defensive alliance of size at most $k$.
    Thus, $S$ is a sufficient reason for $G$ with respect to $\mathcal{M}$ if and only if $H$ has no defensive alliance $X$ of size $1 \leq |X| \leq k$.
    The construction is polynomial because $k < |V_H|$. Introducing the global node $z$ increases the treewidth by at most 1 and attaching leaves does not change it, so $\tw(G) \leq \tw(H) + 1$. This shows that $\mathrm{CSR}_\mathcal{M}$ is co-W[1]-hard.
\end{proof}

\section{Hardness without Node Attributes}
\label{app:edge-only}

We show that CSR, MSR, FMSR, CC, and MCR remain hard in data complexity on graphs without node attributes. Thus, the hardness results persist when explanations fix only edges and counterfactuals are obtained only by deleting edges.
Across all proofs, the idea is to identify node types or colours by the number of attached leaves rather than by node attributes. Thus, we can use the same proof structure as in \Cref{app:completeness}, with only small technical changes to the constructions.

For a graph $G=(V,E)$ without node attributes, we identify a partial instance $S$ with its set $E_S\subseteq E$ of fixed edges. Its completions are exactly the graphs $(V,\bar E)$ with $E_S\subseteq\bar E\subseteq E$, and its size is $|S|=|E_S|$.
Throughout the proofs, we use the $\GML$ formulas
\begin{equation*}
    \operatorname{Leaf}(x):=\exists^{=1}y\,E(x,y),
    \qquad
    T_i(x):=\exists^{=i}y\,
        \bigl(E(x,y)\land\operatorname{Leaf}(y)\bigr),
\end{equation*}
where $i$ is a fixed nonnegative integer. Thus, $T_i(x)$ holds precisely
when $x$ has exactly $i$ neighbours of degree one.
All leaves introduced in the constructions are fresh vertices adjacent only to their attachment vertex.

\begin{theorem}
    CSR is $\coNP$-hard in data complexity on graphs without node attributes.
\end{theorem}

\begin{proof}
    We reduce from \textsc{Non-4-Colourability}.
    Let $H = (V_H, E_H)$ be the input graph.
    Without loss of generality, assume that $E_H \neq \emptyset$.
    We construct the graph $G = (V, E)$ by attaching five new leaves to each original vertex.
    Further, we define the partial instance $S$ that fixes all edges from $E_H$ and exactly two leaf-attachment edges per original vertex.

    \begin{figure}[ht]
        \centering
        \begin{tikzpicture}[
    line cap=round,
    line join=round,
    original/.style={draw=black, line width=.7pt},
    fixed/.style={draw=red!75!black, line width=.65pt},
    optional/.style={draw=blue!70!black, line width=.65pt, dashed},
    vertex/.style={
        circle, draw=black, fill=white, solid, line width=.7pt,
        minimum size=3.4mm, inner sep=0pt, outer sep=0pt
    },
    leaf/.style={vertex, minimum size=2mm, line width=.65pt},
    legend/.style={anchor=west, font=\footnotesize, inner sep=0pt}
]
    \node[font=\small] at (0,2.15) {Original graph $H$};
    \coordinate (h0) at (0,1.2);
    \coordinate (h1) at (-.8,0);
    \coordinate (h2) at (.8,0);

    \draw[original] (h1) -- (h0) -- (h2);
    \foreach \v in {h0,h1,h2}
        \node[vertex] at (\v) {};

    \begin{scope}[xshift=3.9cm]
        \node[font=\small] at (0,2.15) {Constructed graph $G$};
        \coordinate (g0) at (0,1.2);
        \coordinate (g1) at (-.8,0);
        \coordinate (g2) at (.8,0);

        \draw[original] (g1) -- (g0) -- (g2);

        \foreach \v/\a/\b in {
            g0/65/115, g1/145/215, g2/-35/35
        } {
            \foreach \angle in {\a,\b}
                \draw[fixed] (\v) -- ++(\angle:.65)
                    node[leaf,draw=red!75!black] {};
        }

        \foreach \v/\a/\b/\c in {
            g0/35/90/145, g1/110/180/250, g2/-70/0/70
        } {
            \foreach \angle in {\a,\b,\c}
                \draw[optional] (\v) -- ++(\angle:.65)
                    node[leaf,draw=blue!70!black] {};
        }

        \foreach \v in {g0,g1,g2}
            \node[vertex] at (\v) {};
    \end{scope}

    \draw[original] (-1.25,-.55) -- (-.90,-.55);
    \node[legend] at (-.75,-.55) {Original edges (fixed)};
    \draw[fixed] (-1.25,-.95) -- (-.90,-.95);
    \node[legend] at (-.75,-.95) {Fixed leaf edges};
    \draw[optional] (-1.25,-1.35) -- (-.90,-1.35);
    \node[legend] at (-.75,-1.35) {Optional leaf edges};
\end{tikzpicture}
        \caption{
            Illustration of the construction without node attributes. The left side shows the original graph $H$; the right side shows the constructed graph $G$. Black and red edges are fixed by $S$, while blue edges may be deleted in completions. The colours are only for illustration.
        }
        \label{fig:csr-proof-illustration}
    \end{figure}
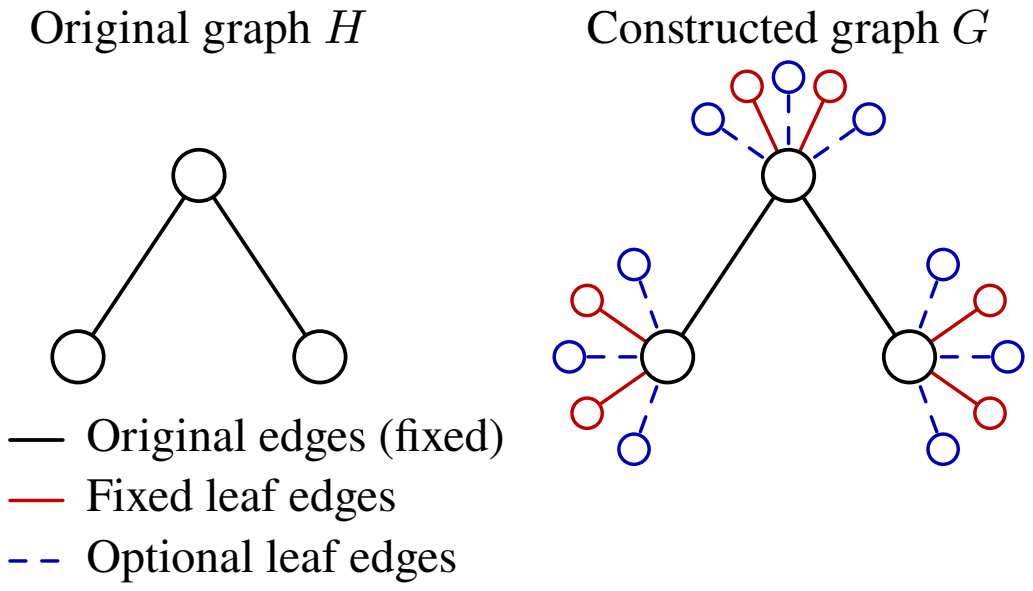

    Let $\bar G$ be a completion of $S$. The added vertices have degree at most one and therefore satisfy none of the formulas $T_2,T_3,T_4,T_5$.
    Further, each original vertex has degree at least two and cannot become a leaf.
    Thus, the number of attached leaves induces a colouring of $V_H$ with colours $\{2,3,4,5\}$, where vertex $v \in V_H$ has colour $i$ iff $\bar G \models T_i(v)$.
    We construct the fixed $\GMLC$ sentence
    \begin{equation*}
        \varphi := \exists x \bigvee_{i=2}^5 \bigl(T_i(x) \land \exists y (E(x,y) \land T_i(y))\bigr).
    \end{equation*}
    Thus, $\varphi$ holds precisely when the encoded colours induce a monochromatic edge of $H$.
    By \Cref{cor:characterisation}, we fix an equivalent GNN $\mathcal{M}$.
    Since each original vertex in $G$ has colour 5 and $E_H \neq \emptyset$, we have $\mathcal{M}(G) = 1$.
    Every assignment of four colours to $V_H$ is realised by a completion of $S$: to assign colour $i$ to a vertex, retain exactly $i$ of its leaf-attachment edges.
    Since $\mathcal{M}(G) = 1$, $S$ is sufficient if and only if every completion satisfies $\varphi$.
    By the correspondence between colourings and completions, this holds precisely when every assignment of four colours induces a monochromatic edge in $H$, which is equivalent to $H$ not being 4-colourable.
    The construction is polynomial and $\mathcal{M}$ is fixed, establishing $\coNP$-hardness in data complexity.
\end{proof}

\begin{theorem}
\label{thm:msr-edge-only}
MSR is $\Sigma_2^\P$-hard in data complexity on graphs without node attributes.
\end{theorem}

\begin{proof}
We reduce from $\exists\forall$-3DNF-$\SAT$, as in the proof of
\Cref{thm:msr-completeness}. Let
$\Psi=\exists X\,\forall Y\,\psi(X,Y)$, where $\psi$ is a disjunction
of terms containing exactly three literal occurrences each.
Without loss of generality, $\psi$ contains the term $z\land z\land z$
for some $z\in Y$: we may add a fresh universally quantified variable
$z$ and this term without changing the truth of $\Psi$, since setting
$z=0$ recovers the original formula. We treat the three occurrences
of $z$ as distinct literal occurrences.

We construct the graph $G=(V,E)$ with one variable
vertex $v_p$ for each $p\in X\cup Y$, one clause vertex for each term
of $\psi$, and one literal vertex for each literal occurrence.
Connect each literal vertex to its variable vertex and its clause vertex.
Attach $2,3,4,5$, and $6$ private leaves to each
existential-variable, universal-variable, clause, positive-literal,
and negative-literal vertex, respectively.
For each $x\in X$, introduce vertices $t_x$ and $f_x$, attach
respectively $7$ and $8$ private leaves to them, and add the edges
$\{v_x,t_x\}$ and $\{v_x,f_x\}$.
For each $y\in Y$, introduce a vertex $b_y$, attach $9$ private
leaves to it, and add the edge $\{v_y,b_y\}$.

Let $E_0$ be the set of all leaf-attachment edges and all edges
between literal vertices and their corresponding variable or clause
vertices. Thus, the edges outside $E_0$ are precisely
\begin{equation*}
    E\setminus E_0
    =\bigl\{\{v_x,t_x\},\{v_x,f_x\}:x\in X\bigr\}
     \cup\bigl\{\{v_y,b_y\}:y\in Y\bigr\}.
\end{equation*}
We call these the \emph{assignment edges}.

For readability, we define the $\GML$ formulas $\operatorname{Ex}(x):=T_2(x)$,
$\operatorname{Un}(x):=T_3(x)$, $\operatorname{Cl}(x):=T_4(x)$,
$\operatorname{Pos}(x):=T_5(x)$, and $\operatorname{Neg}(x):=T_6(x)$,
as well as
\begin{align*}
    \operatorname{Var}(x)&:=\operatorname{Ex}(x)\lor\operatorname{Un}(x), &
    \operatorname{Lit}(x)&:=\operatorname{Pos}(x)\lor\operatorname{Neg}(x).
\end{align*}
The truth-value signals are encoded by the assignment edges as follows:
\begin{align*}
    \mathrm{T}(x)&:=\exists y\,
       \bigl(E(x,y)\land T_7(y)\bigr),\\
    \mathrm{F}(x)&:=\exists y\,
       \bigl(E(x,y)\land T_8(y)\bigr),\\
    \mathrm{B}(x)&:=\exists y\,
       \bigl(E(x,y)\land T_9(y)\bigr).
\end{align*}
As in the attributed proof, define
\begin{align*}
\operatorname{SatLit}(x):={}&
\Bigl(\operatorname{Pos}(x)\land\exists y\,
  \bigl(E(x,y)\land
    ((\operatorname{Ex}(y)\land\mathrm{T}(y))\lor
     (\operatorname{Un}(y)\land\mathrm{B}(y)))\bigr)\Bigr)\\
&\lor
\Bigl(\operatorname{Neg}(x)\land\exists y\,
  \bigl(E(x,y)\land
    ((\operatorname{Ex}(y)\land\mathrm{F}(y))\lor
     (\operatorname{Un}(y)\land\neg\mathrm{B}(y)))\bigr)\Bigr).
\end{align*}
Consider the fixed $\GMLC$ sentence
$\varphi:=\varphi_1\land\varphi_2\land\varphi_3\land\varphi_4$,
where
\begin{align*}
    \varphi_1&:=\forall x\,\exists y\,E(x,y),\\
    \varphi_2&:=\forall x\,\Bigl(\operatorname{Lit}(x)\rightarrow
       \bigl(\exists y\,(E(x,y)\land\operatorname{Var}(y))\bigr)
       \land
       \bigl(\exists y\,(E(x,y)\land\operatorname{Cl}(y))\bigr)\Bigr),\\
    \varphi_3&:=\forall x\,
       \bigl(\operatorname{Ex}(x)\rightarrow
              (\mathrm{T}(x)\lor\mathrm{F}(x))\bigr),\\
    \varphi_4&:=\exists x\,\Bigl(\operatorname{Cl}(x)\land
       \exists^{\geq3}y\,
       \bigl(E(x,y)\land\operatorname{SatLit}(y)\bigr)\Bigr).
\end{align*}
The sentence $\varphi_1$ excludes isolated vertices,
$\varphi_2$ requires each literal vertex to retain its variable
and clause neighbours, $\varphi_3$ requires each existential
variable to receive a truth-value signal, and $\varphi_4$
requires a satisfied term.
All leaf counts in these formulas are fixed constants, so $\varphi$
does not depend on $\Psi$.
By \Cref{cor:characterisation}, we fix an equivalent GNN $\mathcal{M}$.
The graph $G$ satisfies $\varphi$: all assignment edges are
present, and the added term $z\land z\land z$ is satisfied because
$\mathrm{B}(v_z)$ holds. Thus $\mathcal{M}(G)=1$.

We first establish that every sufficient reason $S$ for $G$
fixes all edges in $E_0$.
If a private-leaf edge were absent from $E_S$, then the completion
$(V,E_S)$ would contain an isolated vertex and violate
$\varphi_1$, contradicting sufficiency.
Thus all private-leaf edges are fixed in $S$.
Every non-leaf vertex consequently retains at least two private-leaf
neighbours in every completion of $S$; hence no such vertex becomes
a leaf, and its number of leaf neighbours remains unchanged.
Consequently, the formulas $T_i$ identify the same vertices
in every completion, and the truth-value signals depend only
on the assignment edges.
If an edge from a literal vertex to its unique variable or clause
vertex were absent from $E_S$, then the completion $(V,E_S)$
would violate $\varphi_2$. This again contradicts sufficiency.
Therefore $E_0\subseteq E_S$.

Next, for each $x\in X$, a sufficient reason must fix at least
one of $\{v_x,t_x\}$ and $\{v_x,f_x\}$.
Otherwise, $(V,E_S)$ would have
$\operatorname{Ex}(v_x)$ but neither $\mathrm{T}(v_x)$ nor
$\mathrm{F}(v_x)$, violating $\varphi_3$.
Consequently, every sufficient reason has size at least $k:=|E_0|+|X|$.
Moreover, a sufficient reason $S$ of size at most $k$
must fix exactly $E_0$ and one of the two assignment edges
for each $x\in X$, and no other edges.
The chosen edges therefore determine an assignment
$\alpha:X\to\{0,1\}$, with $\alpha(x)=1$ if
$\{v_x,t_x\}\in E_S$ and $\alpha(x)=0$ otherwise.

Suppose that such a sufficient reason $S$ exists.
For an arbitrary assignment $\beta:Y\to\{0,1\}$,
consider the completion with edge set
\begin{equation*}
    E_S\cup
    \bigl\{\{v_y,b_y\}:y\in Y,\ \beta(y)=1\bigr\}.
\end{equation*}
In this completion the existential predicates $\mathrm{T}$ and
$\mathrm{F}$ represent exactly $\alpha$, and the universal
predicate $\mathrm{B}$ represents exactly $\beta$.
As $S$ is sufficient, the completion satisfies $\varphi_4$.
Each clause vertex has exactly three literal neighbours, and
$\operatorname{SatLit}$ holds at a literal vertex exactly when the
corresponding literal is true under $(\alpha,\beta)$.
Thus $\psi(\alpha,\beta)$ is true.
Since $\beta$ was arbitrary, $\Psi$ is true.

Conversely, suppose $\Psi$ is true and let $\alpha$ witness it.
Define a partial instance $S_\alpha$ with fixed edge set
\begin{equation*}
    E_{S_\alpha}:=E_0
    \cup\bigl\{\{v_x,t_x\}:x\in X,\ \alpha(x)=1\bigr\}
    \cup\bigl\{\{v_x,f_x\}:x\in X,\ \alpha(x)=0\bigr\}.
\end{equation*}
Clearly, $|S_\alpha|=k$.
In every completion of $S_\alpha$, all private-leaf and incidence
edges remain present, so $\varphi_1$ and $\varphi_2$ hold;
$\varphi_3$ holds because one assignment edge is fixed for each
existential variable.
Let $\beta$ be the universal assignment induced by the
presence of the edges $\{v_y,b_y\}$ in this completion.
Since $\psi(\alpha,\beta)$ is true, one term has all three
literals satisfied. Their literal vertices satisfy
$\operatorname{SatLit}$: the existential signal for each such literal
is fixed by $S_\alpha$, and the universal signals agree with
$\beta$. Any additional existential assignment edges can only
make more literals satisfy $\operatorname{SatLit}$.
Thus $\varphi_4$ holds in every completion, and $S_\alpha$
is sufficient.

We have proved that $\Psi$ is true if and only if
$G$ admits a sufficient reason of size at most $k$.
The construction is polynomial and $\mathcal{M}$ is fixed,
which proves $\Sigma_2^\P$-hardness.
\end{proof}

\begin{theorem}
\label{thm:fmsr-edge-only}
FMSR is $\FP^\NP$-hard in data complexity on graphs without node attributes, under polynomial-time Turing reductions.
\end{theorem}

\begin{proof}
We adapt the reduction from \textsc{Non-4-Colourability} used in
\Cref{thm:fmsr-completeness}.
Let $H=(V_H,E_H)$ be the input graph.
Without loss of generality, assume that $E_H\neq\emptyset$.
We construct $G=(V,E)$ by subdividing each edge $e=\{u,v\}\in E_H$
with a new vertex $w_e$, called an edge-vertex, adjacent to $u$ and $v$.
For every $v\in V_H$, introduce two auxiliary vertices
$a_v$ and $b_v$, together with edges $\{v,a_v\}$ and $\{v,b_v\}$.
Attach respectively $2,3,4$, and $5$ private leaves to every
original vertex $v$, edge-vertex $w_e$, auxiliary vertex $a_v$,
and auxiliary vertex $b_v$.

Let $E_0$ consist of all private-leaf edges and all incidence
edges $\{u,w_e\}$ with $u\in e$.
The only edges outside $E_0$ are the \emph{colour edges}
$\{v,a_v\}$ and $\{v,b_v\}$ for $v\in V_H$.
Let $S_0$ be the partial instance with $E_{S_0}=E_0$.

For readability, we define the $\GML$ formulas $\operatorname{Node}(x):=T_2(x)$ and
$\operatorname{Edge}(x):=T_3(x)$,
as well as
\begin{align*}
    P_1(x)&:=\exists y\,\bigl(E(x,y)\land T_4(y)\bigr), &
    P_2(x)&:=\exists y\,\bigl(E(x,y)\land T_5(y)\bigr).
\end{align*}
For $v\in V_H$, the presence or absence of its two colour edges
determines the two Boolean values $P_1(v)$ and $P_2(v)$.
We use these to encode four colours:
\begin{align*}
    c_1(x)&:=\neg P_1(x)\land\neg P_2(x), &
    c_3(x)&:=P_1(x)\land\neg P_2(x), \\
    c_2(x)&:=\neg P_1(x)\land P_2(x), &
    c_4(x)&:=P_1(x)\land P_2(x).
\end{align*}
Consider the fixed $\GMLC$ sentence
$\varphi:=\varphi_1\land\varphi_2\land\varphi_3$, where
\begin{align*}
    \varphi_1&:=\forall x\,\exists y\,E(x,y),\\
    \varphi_2&:=\forall x\,\Bigl(\operatorname{Edge}(x)\rightarrow
       \exists^{\geq2}y\,(E(x,y)\land\operatorname{Node}(y))\Bigr),\\
    \varphi_3&:=\exists x\,\Bigl(\operatorname{Edge}(x)\land
       \bigvee_{i=1}^4\exists^{\geq2}y\,
       (E(x,y)\land\operatorname{Node}(y)\land c_i(y))\Bigr).
\end{align*}
The first conjunct excludes isolated vertices, the second
requires each edge-vertex to retain its two original endpoints,
and the third detects a monochromatic edge of $H$.
By \Cref{cor:characterisation}, we fix an equivalent GNN $\mathcal{M}$.
Since every original vertex in $G$ has
colour 4, every edge-vertex in $G$ has two original endpoints,
and $E_H\neq\emptyset$, we have $\mathcal{M}(G)=1$.

We first show that every sufficient reason $S$ for $G$
fixes all edges in $E_0$.
If a private-leaf edge were absent from $E_S$, then the
completion $(V,E_S)$ would have an isolated vertex and violate
$\varphi_1$. Thus every private-leaf edge is fixed.
Since every non-leaf vertex has at least two fixed private-leaf
neighbours, its type is preserved across all completions;
in particular, $\operatorname{Node}$ and $\operatorname{Edge}$ continue to
identify exactly the original and edge-vertices.
If an incidence edge $\{u,w_e\}$ were absent from $E_S$,
then the completion $(V,E_S)$ would give $w_e$ at most one
neighbour satisfying $\operatorname{Node}$ and violate $\varphi_2$.
This contradicts sufficiency. Consequently,
$E_0\subseteq E_S$ for every sufficient reason $S$.

We next claim that $S_0$ is sufficient if and only if $H$ is not
4-colourable.
Every completion of $S_0$ retains all private-leaf and incidence
edges, and therefore satisfies $\varphi_1\land\varphi_2$.
The only optional edges are $\{v,a_v\}$ and $\{v,b_v\}$,
which independently determine the two bits $P_1(v),P_2(v)$ at each
$v\in V_H$.
Thus the completions of $S_0$ correspond bijectively to all
assignments of four colours to the vertices of $H$.
In such a completion, $\varphi_3$ holds precisely when some
edge of $H$ has equally coloured endpoints.
Since $\mathcal{M}(G)=1$, it follows that $S_0$ is sufficient if and only if $H$ is not 4-colourable.

If $H$ is not 4-colourable, then $S_0$ is sufficient and
$E_{S_0}\subseteq E_S$ for every sufficient reason $S$.
It is therefore the unique inclusion-minimal sufficient reason.
If $H$ is 4-colourable, then $S_0$ is not sufficient and thus
cannot be an answer to FMSR.
Consequently, every valid FMSR output $S^*$ satisfies
$E_{S^*}=E_0$ if and only if $H$ is not 4-colourable.
We can therefore decide \textsc{Non-4-Colourability} by
constructing $G$, invoking an FMSR oracle, and comparing its
output with $E_0$.
Complementing the answer decides \textsc{4-Colourability},
an $\NP$-complete problem. Hence polynomial-time Turing access
to FMSR can simulate every $\FP^\NP$ computation.
The construction and comparison are polynomial-time, and
$\mathcal{M}$ is fixed. This establishes the claimed
$\FP^\NP$-hardness.
\end{proof}

\begin{theorem}
    CC is $\#\P$-hard in data complexity on graphs without node attributes.
\end{theorem}

\begin{proof}
    We reduce from $\#$\textsc{IndependentSet}.
    Let $H = (V_H, E_H)$ be the input graph.
    We construct $G = (V, E)$ by keeping the vertices and edges of $H$, and attaching three new leaves to each vertex in $V_H$.
    Let $S$ be the partial instance fixing all edges except for exactly one leaf-attachment edge per original vertex.

    Each original vertex in a completion of $S$ retains at least two leaf neighbours and therefore cannot itself become a leaf.
    Consequently, $T_2$ holds precisely at the original vertices whose unfixed leaf-attachment edge is deleted.
    We construct the fixed $\GMLC$ sentence
    \begin{equation*}
        \varphi := \lnot \exists x \bigl( T_2(x) \land \exists y (E(x,y) \land T_2(y)) \bigr) .
    \end{equation*}
    Thus, $\varphi$ holds in a completion $\bar G$ of $S$ precisely when the set $X = \{v \in V_H : \bar G \models T_2(v)\}$ forms an independent set in $H$.

    By \Cref{cor:characterisation}, we fix an equivalent GNN $\mathcal{M}$.
    Since no vertex in $G$ satisfies $T_2$, we have $\mathcal{M}(G) = 1$.
    Thus, the prediction-preserving completions of $S$ correspond bijectively to the independent sets in $H$.
    The construction is polynomial and $\mathcal{M}$ is fixed, establishing $\#\P$-hardness in data complexity.
\end{proof}

\begin{theorem}
    MCR is $\NP$-hard in data complexity on graphs without node attributes.
\end{theorem}

\begin{proof}
    We reduce from \textsc{Vertex Cover}.
    Let $(H,k)$ be an instance, where $H=(V_H,E_H)$.
    Without loss of generality, assume that $E_H\neq\emptyset$.
    We construct $G=(V,E)$ by keeping the vertices and edges of $H$
    and attaching three new leaves to each vertex in $V_H$.
    The deletion budget remains $k$.

    We define the $\GML$ formula
    \begin{equation*}
        U(x) := T_0(x)\lor T_1(x)\lor T_2(x),
    \end{equation*}
    and construct the fixed $\GMLC$ sentence
    \[
        \varphi:= \lnot\exists x\bigl(
            \lnot U(x)\land\exists y(E(x,y)\land \lnot U(y))
        \bigr).
    \]
    Let $G'$ be a graph obtained from $G$ by removing edges.
    Then, $G' \models \varphi$ precisely when vertices satisfying $U$ form a vertex cover of $G'$.
    By \Cref{cor:characterisation}, we fix an equivalent GNN $\mathcal{M}$.
    Since no original vertex satisfies $U$ and $E_H\neq\emptyset$, we have $\mathcal{M}(G)=0$.

    Suppose that $H$ has a vertex cover $X$ of size at most $k$.
    We obtain $G'$ by deleting one leaf-attachment edge at each
    vertex in $X$. Every original vertex retains at least two
    leaf neighbours and therefore cannot become a leaf.
    Consequently, $U$ holds at all original vertices
    in $X$. Since $X$ covers every edge of $H$ and each added vertex satisfies $U$, we have $\mathcal{M}(G')=1$ and
    $d(G,G')=|X|\le k$.

    Conversely, suppose that deleting a set $F \subseteq E$,
    with $|F| \le k$, yields a counterfactual $G'$.
    Let $X_0$ consist of the original vertices for which at least
    one leaf-attachment edge belongs to $F$.
    Every original vertex outside $X_0$ retains all three attached
    leaves and therefore does not satisfy $U$ in $G'$.
    Since $\mathcal{M}(G') = 1$, every original edge with both
    endpoints outside $X_0$ must have been deleted.

    We extend $X_0$ by choosing one endpoint of each edge in
    $F\cap E_H$. The resulting set $X$ covers every edge of $H$,
    and $|X| \leq k$.
    Thus, $H$ has a vertex cover of size at most $k$ if and only if
    $G$ has a counterfactual at distance at most $k$.
    The construction is polynomial and $\mathcal{M}$ is fixed,
    establishing $\NP$-hardness in data complexity.
\end{proof}

\end{document}